\pdfoutput=1
\documentclass[11pt,a4paper]{article}
\usepackage[margin=2.2cm]{geometry}
\usepackage[T1]{fontenc}
\usepackage{lmodern}
\usepackage{textcomp}
\usepackage{amsmath,amssymb}
\usepackage{bm}
\usepackage{graphicx}
\usepackage{adjustbox}
\usepackage[labelfont=bf,font=small,justification=justified,singlelinecheck=false]{caption}
\usepackage{booktabs}
\usepackage{tabularx}
\usepackage{array}
\usepackage{xcolor}
\usepackage{url}
\usepackage[super,sort&compress]{natbib}
\setcitestyle{citesep={,}}
\usepackage[colorlinks=true,linkcolor=blue!50!black,citecolor=blue!50!black,urlcolor=blue!50!black]{hyperref}
\usepackage{setspace}
\DeclareCaptionLabelSeparator{bar}{ | }
\renewcommand{\figurename}{Fig.}
\newcolumntype{L}[1]{>{\raggedright\arraybackslash}p{#1}}
\newcommand{\model}{Rescene-S2S}
\newcommand{\ltname}{Sonny-ENS}
\newcommand{\vb}[1]{\bm{#1}}
\newcommand{\ED}[1]{Extended Data Fig.~#1}
\newcommand{\EDT}[1]{Extended Data Table~#1}

\title{\textbf{Enhancing global subseasonal forecasts with the\\ multi-clock generative model \model}}
\author{
Minjong Cheon$^{1,*}$\\[4pt]
\small\textit{$^{1}$Department of Computer Science, Korea National Open University, Seoul, Republic of Korea}\\
\small $^{*}$\href{mailto:jmj2316@mail.knou.ac.kr}{jmj2316@mail.knou.ac.kr} \quad ORCID 0000-0001-7589-4078
}
\date{December 2026}

\begin{document}

\maketitle

\begin{abstract}
Subseasonal-to-seasonal (S2S) forecasts two to six weeks ahead support agriculture, energy and disaster management;
however, both operational dynamical ensembles and compact data-driven models have struggled to provide skillful
forecasts at week 3 and beyond. Here we develop \model{}, a multi-clock generative model that combines a slow clock,
which generates week means in the latent space of a geophysical autoencoder, with two fast clocks that step the full
1.5$^\circ$ atmospheric state on the grid, to predict the week-3 to week-6 mean anomalies of the global atmosphere.
\model{} is significantly better than the ensemble mean of the 50-member extended-range ensemble of the European
Centre for Medium-Range Weather Forecasts (ECMWF) in all 48 global comparisons of root-mean-square error and anomaly
correlation for six variables on the 91 issue dates of 2022, and it raises the week-3 anomaly correlation of 2-m
temperature from 0.548 to 0.687. It also has a lower root-mean-square error than the machine-learning model FuXi-S2S
for every variable and lead, and its 64-member ensemble has higher decile-event Brier skill than both ensembles for
every variable verified at every lead. We further perform oracle, ablation and initial-information denial experiments,
which show that week-3 skill is inherited from the synoptic evolution of week 2 and that the spatial pattern of weeks
5--6 comes from the tropical atmosphere and sea surface temperature. This study highlights \model{} as an accurate and
efficient tool for subseasonal prediction, trained on 40 years of reanalysis with two to three graphics processing
units.
\end{abstract}

\section{Introduction}
Subseasonal-to-seasonal (S2S) forecasting targets lead times of two weeks to two months, between medium-range
weather forecasts and seasonal outlooks. Forecasts in this range support decisions in agriculture, energy, water
management and public health that are made weeks in advance, and early warnings of heatwaves, cold spells and heavy
precipitation three to six weeks ahead are of particular value\cite{vitart2018}. However, the range has long been
regarded as a predictability desert\cite{vitart2017}: the initial-condition signal that drives weather prediction has
largely decayed, while the boundary forcing that drives seasonal prediction has not yet dominated. To close this gap,
the international S2S Prediction Project has collected the extended-range forecasts of 11 operational centers and made
them available for research\cite{vitart2017}.

Skill at weeks 3--6 comes from slowly varying components of the climate system. The Madden--Julian Oscillation (MJO),
the dominant mode of tropical intraseasonal variability on time scales of 30--90 days, modulates weather worldwide
through teleconnections\cite{zhang2005}. Anomalies of sea surface temperature, such as those of the El Ni\~no--Southern
Oscillation, of soil moisture and of sea ice persist for weeks to months, and large anomalies of the stratospheric
polar vortex descend into the troposphere and are followed by anomalous weather regimes for up to two
months\cite{baldwin2001}. Because these sources are active only intermittently, S2S skill appears in windows of
opportunity rather than uniformly\cite{mariotti2020}. A forecast model must therefore represent both the slow sources
of predictability and the synoptic weather that they modulate.

Approaches to S2S prediction can be classified into three categories: statistical, dynamical and data-driven.
Statistical models, such as the linear inverse model (LIM)\cite{penland1995}, describe the slow evolution of
large-scale anomalies with linear dynamics fitted to historical records. They are computationally efficient, but their
linear assumptions limit their ability to represent the nonlinear evolution of the atmosphere. Dynamical models, such
as the extended-range Integrated Forecasting System (IFS) of the European Centre for Medium-Range Weather Forecasts
(ECMWF), integrate the equations of the atmosphere, ocean and land from an observed initial state and run as ensembles
to represent uncertainty; the ECMWF extended-range ensemble is issued twice a week with 50 perturbed members out to 46
days. However, these models are computationally intensive and require reforecasts to correct their systematic errors,
and their skill at weeks 3--6 has historically been modest and geographically uneven\cite{vitart2017}.

Recently, machine learning has transformed medium-range weather prediction. Pangu-Weather\cite{pangu} obtained
stronger deterministic forecasts than the operational IFS for all tested variables, GraphCast\cite{graphcast}
outperformed the most accurate operational deterministic system on 90\% of 1{,}380 verification targets, and the
diffusion-based ensemble GenCast\cite{gencast} was more skillful than the ECMWF ensemble on 97.2\% of 1{,}320 targets.
However, these models were designed for lead times of up to 10--15 days. When they are run into the S2S range, the
ChaosBench benchmark shows that the performance of PanguWeather, GraphCast and FourCastNetV2 collapses to that of an
unskilled climatology\cite{chaosbench}. Early S2S applications therefore turned to ensembles: Weyn et
al.\cite{weyn2021} showed that a large ensemble of deep-learning weather prediction models retains skill relative to
climatology beyond two weeks and is only modestly inferior to the ECMWF S2S ensemble over land at lead times of 4 and
5--6 weeks.

Dedicated machine-learning S2S models followed. FuXi-S2S\cite{fuxis2s}, trained on 72 years of daily ERA5\cite{era5}
statistics, outperforms the ECMWF S2S ensemble for total precipitation and outgoing longwave radiation and extends
skillful MJO prediction from 30 to 36 days. FengWu-W2S\cite{fengwuw2s} adds ocean--atmosphere--land coupling to the
FengWu framework and generates 6-hourly forecasts up to 42 days with perturbed initial conditions and model
parameters. TianQuan-S2S\cite{tianquan} integrates the climatological state into a vision transformer, injects
learnable noise into every layer and outperforms ECMWF-S2S and FuXi-S2S in key variables up to 45 days. AIFS-SUBS\cite{aifssubs}
adapts the CRPS-trained AIFS-CRPS\cite{aifscrps} of ECMWF to a 24-hour time step; across weeks 2--6 it matches the
probabilistic skill of the operational IFS and extends skillful forecasts of the convective component of the MJO by
eight days. OmniCast\cite{omnicast} combines a variational autoencoder with a masked latent diffusion transformer that
generates 44 daily frames and reaches state-of-the-art S2S performance on ChaosBench. Table~\ref{tab:steps}
summarizes the time steps and training data of these models.

Despite these advances, previous studies still have the following limitations. Firstly, these systems are large, are
trained on long records and are mostly autoregressive at daily or sub-daily steps, so that a six-week forecast
requires 42 to 168 model steps over which errors accumulate (Table~\ref{tab:steps}). Secondly, a compact model that
forecasts week means directly is cheap and naturally targets the slow, predictable component of the signal, but it
trails operational ensembles at week 3. Our own such model has a higher anomaly correlation than the IFS ensemble mean
at weeks 5 and 6 on the 2022 issue dates but trails it at week 3 for 500-hPa geopotential (Z500) and 700-hPa specific
humidity (Q700) (Table~\ref{tab:main}, last column), and the reason for this deficit has not been established. Lastly,
few studies have examined which parts of the initial state supply the skill of data-driven S2S models at weeks 3--6,
which limits the physical understanding of their forecasts.

\begin{table}[!tbp]
\centering
\scriptsize
\setlength{\tabcolsep}{4pt}
\caption{\textbf{Time steps and training data of machine-learning S2S models.} Steps to day 42: model steps needed to
reach a lead of 42 days. Training data: the reanalysis years used for training, as stated in each study. \model{} is
listed by clock; the slow clock generates the week-3 to week-6 means at once by eight-step masked generation, and the
fused 64-member ensemble is the fused mean plus the GridClock member deviations (Methods).}
\label{tab:steps}
\begin{adjustbox}{max width=\textwidth}
\begin{tabular}{L{2.6cm}L{2.3cm}L{1.9cm}L{3.9cm}L{4.4cm}}
\toprule
Model & Time step & Steps to day 42 & Training data & Ensemble \\
\midrule
FuXi-S2S\cite{fuxis2s} & 1 day & 42 & ERA5, 72 years & 51 members; perturbations of hidden features \\
FengWu-W2S\cite{fengwuw2s} & 6 h & 168 & ERA5, 1979--2016 & 30--100 members; perturbed initial conditions and model parameters \\
TianQuan-S2S\cite{tianquan} & one model per lead (15--45 days, every 5 days) & 1 per lead & ERA5, 1979--2015 & 51 members; learnable noise in every transformer layer \\
AIFS-SUBS\cite{aifssubs} & 24 h & 42 & ERA5, 1979--2006 and 2012--2024; operational analyses, 2020--2024 & noise-conditioned members; 10 in reforecasts \\
OmniCast\cite{omnicast} & 24 h (latent frames) & 42 & ERA5, 1979--2020 & 50 members; independent diffusion sampling \\
\midrule
\model{}: slow clock & 1 week & 1 (eight unmasking steps) & ERA5, 1979--2018 & 64 members \\
\model{}: GridClock & 24 h & 42 & ERA5, 1979--2018 & 64 members; noise injection \\
\model{}: \ltname{} & 12 h & 56 (to day 28) & ERA5, 1979--2018 & 18 members; 3 checkpoints $\times$ 6 dropout masks \\
\bottomrule
\end{tabular}
\end{adjustbox}
\end{table}

The difficulty can be stated in terms of the available data. Week-mean anomalies at weeks 3--6 combine a slow
component (trend, boundary forcing and stratospheric memory), which is learnable from week-to-week statistics, with a
residual of synoptic evolution through weeks 1--2, which is learnable from day-to-day dynamics. The reanalysis record
of 1979--2018 holds about 600 effectively independent weeks for the first and about 15{,}000 daily transitions for the
second. A forecast model must therefore learn the two components from records of very different sizes.

\begin{figure}[!tbp]
\centering
\centerline{\includegraphics[width=\textwidth]{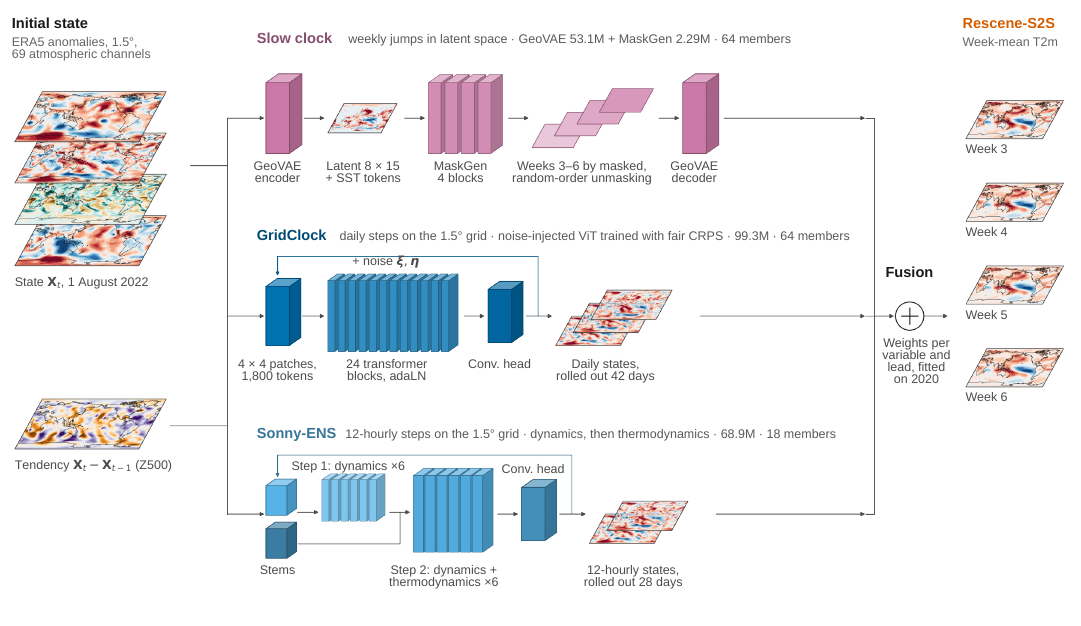}}
\caption{\textbf{\model.} The initial state $\vb{X}_t$ and its tendency $\vb{X}_t-\vb{X}_{t-1}$ feed three clocks. The
slow clock encodes the atmosphere with a frozen GeoVAE and, with a masked generative transformer (MaskGen) that jumps
between week means, generates the week-3 to week-6 latent frames jointly with SST tokens (64 members). Two fast clocks
step the 1.5$^\circ$ grid: GridClock, a noise-injected vision transformer trained with the fair continuous ranked
probability score (CRPS), steps daily and is rolled out for 42 days (64 members); \ltname{}, a two-stage transformer
that embeds dynamics and thermodynamics separately, steps every 12\,h and runs as an 18-member deep ensemble. A fusion
with weights per variable and lead, fitted on 2020, combines the candidates of the three clocks into the week-3 to
week-6 means $\hat{\vb{Y}}$. All maps are for the initialization of 1 August 2022. The input maps (left) are the ERA5
Z500, T2m, Q700 and mean sea-level pressure anomalies and the Z500 tendency; the thumbnails in the clock lanes are
illustrative ERA5 fields (the initial SST anomaly for the SST tokens and T2m anomalies of days 0--2 for the rolled-out
states); the output maps (right) are the week-3 to week-6 mean T2m forecasts of \model{}.}
\label{fig:arch}
\end{figure}

This study aims to develop a data-driven S2S model that is compact, accurate and probabilistic at weeks 3--6. We first
show that the week-3 deficit of a compact model has two causes, which we call the week-2 bottleneck and the
compression bottleneck. We then present \model{}, a multi-clock generative model that removes both
(Fig.~\ref{fig:arch}). It extends the clock structure of Rescene\cite{rescene}, in which a slow clock anchors a frozen
weather model to a calendar climatology for stable century-long climate emulation, to the subseasonal range. A slow clock jumps between week means in the latent space of a geophysical variational
autoencoder and carries the trend, boundary-forced and stratospheric signal, while two fast clocks, GridClock and
\ltname{}, step the full 1.5$^\circ$ atmospheric state on the grid and supply the synoptic evolution of weeks 1--4. Unlike
the models of Table~\ref{tab:steps}, \model{} therefore reaches weeks 3--6 without stepping a single model through six
weeks: the slow clock covers them in one generation, and the fast clocks are needed only for the first four weeks. We
evaluate \model{} against the 50-member ECMWF extended-range ensemble and the 51-member FuXi-S2S ensemble on the 91
issue dates of 2022 and conduct ablation experiments to quantify the contribution of each clock. Lastly, we replace
regions of the initial state with climatology to identify the sources of skill at each lead. By combining these
analyses, we aim to provide both an accurate S2S model and an understanding of where its skill comes from.

\section{Results}

\subsection{Overview of \model{}}
\model{} forecasts the standardized week-mean anomalies of weeks 3--6 on a 1.5$^\circ$ latitude--longitude grid
(Methods), following the slow- and fast-clock structure of Rescene\cite{rescene}. Its state holds 70 variables: geopotential, temperature, zonal and meridional wind and specific humidity on
13 pressure levels from 50 to 1000\,hPa, 2-m temperature (T2m), 10-m winds, mean sea-level pressure and sea surface
temperature (SST). From the initial state and its recent tendency, three clocks produce candidate forecasts
(Fig.~\ref{fig:arch}). First, the slow clock encodes the 69 atmospheric channels with a frozen geophysical variational
autoencoder (GeoVAE; 53.1 million parameters) into a $512\times8\times15$ latent and appends eight SST token channels.
A masked generative transformer (MaskGen; 2.29 million parameters) then generates the week-3 to week-6 latent frames
jointly with the ocean and draws 64 members. Second, GridClock, a 99.3-million-parameter noise-injected vision
transformer\cite{vit}, advances the full grid state by one day and is rolled out for 42 days as a 64-member ensemble.
Third, \ltname{}\cite{sonnyens}, a 68.9-million-parameter two-stage transformer that follows the StepsNet design of
Sonny\cite{sonny}, advances its own 82-channel state, which adds vertical velocity, every 12\,h for 28 days and runs
as an 18-member deep ensemble.

For each target week, a fusion combines the slow-clock candidates with the week means of the two fast clocks, using
weights fitted on the 122 validation initializations of 2020. All networks are trained on ERA5\cite{era5} for
1979--2018, all choices are made on the validation years 2019--2020, and the test year 2022 is scored once. We compare
\model{} with the IFS extended-range ensemble from WeatherBench2\cite{wb2} on its 91 Monday and Thursday issue dates.
The anomalies of both systems are computed against the same ERA5 climatology, and neither system is calibrated with
reforecasts. Skill is measured mainly by the root-mean-square error (RMSE) and the anomaly correlation coefficient
(ACC) of the week means (Methods).

\subsection{Bottlenecks of compact data-driven models}
\begin{figure}[!tbp]
\centering
\centerline{\includegraphics[width=\textwidth]{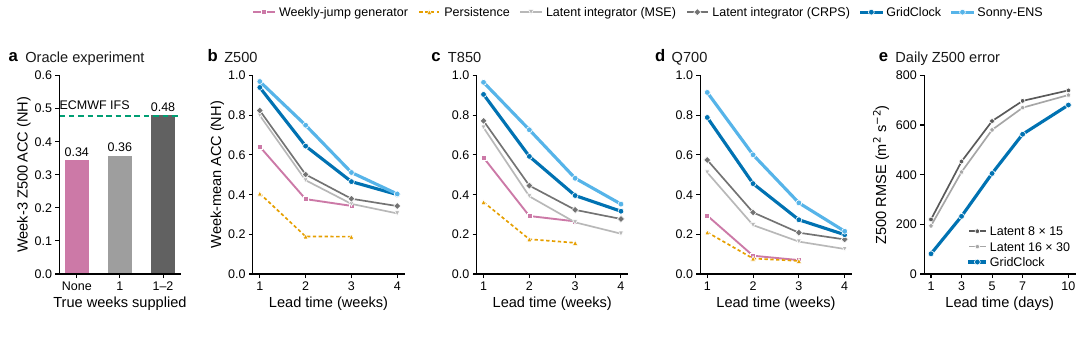}}
\caption{\textbf{The week-2 bottleneck and the compression bottleneck} (validation 2019--2020; \ltname{}: 2020).
\textbf{a}, Week-3 NH Z500 ACC of the weekly-jump generator when no true week, the true week-1 mean or the true
week-1 and week-2 means are made visible; the dashed line is the IFS ensemble on the 2022 issue dates (0.476).
Supplying weeks 1 and 2 lifts the generator to 0.48, comparable to the IFS ensemble on the 2022 issue dates.
\textbf{b}--\textbf{d}, Week-mean NH ACC against lead (weeks 1--4) for Z500 (\textbf{b}), T850 (\textbf{c}) and Q700
(\textbf{d}): the weekly-jump generator, persistence, the latent daily integrators trained with a mean-squared-error
loss or the fair CRPS, GridClock and \ltname{}. \textbf{e}, Daily Z500 RMSE against lead (days 1--10) of the latent
integrators on $8\times15$ and $16\times30$ latent grids and of GridClock: the latent integrators start from a day-1
error of 194--220\,m$^2$\,s$^{-2}$, while GridClock on the grid reaches 81\,m$^2$\,s$^{-2}$.}
\label{fig:bottleneck}
\end{figure}

First, we examine why a compact model that jumps between week means trails the IFS ensemble at week 3. To locate the
deficit, we perform an oracle experiment on the validation years, in which the true means of earlier weeks are made
visible to the slow clock's weekly-jump generator (MaskGen; Fig.~\ref{fig:bottleneck}a). Supplying the true week-1
mean barely changes its week-3 Z500 skill (Northern Hemisphere (NH, 20--80$^\circ$\,N) ACC $0.343\rightarrow0.357$),
whereas supplying the true means of weeks 1 \emph{and} 2 lifts it to 0.480, comparable to the 0.476 of the IFS
ensemble on the 2022 issue dates. In addition, the generator's own week-2 prediction is barely better than its week-3
one (0.377 against 0.343). These results indicate that week-3 skill is largely inherited from week 2. With about 600
effectively independent weeks in 1979--2018, a weekly-jump generator cannot learn the synoptic evolution that carries
this skill. We refer to this limitation as the week-2 bottleneck.

The same record holds about 15{,}000 daily transitions, which is enough to learn short-range dynamics. A natural
remedy is therefore a daily integrator that steps the latent space of the autoencoder. However, such an integrator
inherits the compression error from its first step: its day-1 Z500 error is 220\,m$^2$\,s$^{-2}$
(Fig.~\ref{fig:bottleneck}e). This is because the autoencoder discards the small-scale, fast-growing structure from
which week-2 evolution develops, so that the latent integrator plateaus. A deterministic latent integrator lifts the
system's own week-2 Z500 NH ACC from 0.377 to 0.472, and its six deterministic variants stay between 0.417 and 0.491
(Fig.~\ref{fig:bottleneck}b--d and \EDT{\ref{edtab:variants}}). Training the larger 15.5-million-parameter network as a
stochastic generator with the fair continuous ranked probability score (CRPS) moves it only from 0.491 to 0.501. We
refer to this limitation as the compression bottleneck.

\subsection{Removing the bottlenecks with fast clocks on the grid}
Next, we move the daily integrator from the latent space to the grid. GridClock, which sees the full-resolution state
at every step, reaches a day-1 Z500 error of 81\,m$^2$\,s$^{-2}$, against 194--220\,m$^2$\,s$^{-2}$ for the latent
integrators (Fig.~\ref{fig:bottleneck}e). As a result, it lifts the week-2 Z500 NH ACC to 0.644 and reaches a week-3
value of 0.465, close to the oracle value of 0.480. Its linear-head, convolutional-head and grown variants agree within
0.010 in validation NH ACC (\EDT{\ref{edtab:variants}}), indicating that the gain comes from stepping on the grid
rather than from a particular architecture. Humidity improves most: the week-2 Q700 NH ACC rises from 0.092 for the
weekly-jump generator to 0.310 for the stochastic latent integrator and to 0.455 for GridClock. Furthermore,
\ltname{}, which steps the grid every 12\,h and separates dynamics from thermodynamics, lifts the week-2 Z500 NH ACC to
0.749 and the week-2 Q700 NH ACC to 0.600 (validation 2020; Fig.~\ref{fig:bottleneck}b--d). These results demonstrate
that the fast clocks supply the week-2 evolution that the slow clock cannot learn, which removes the week-2
bottleneck.

\subsection{Performance evaluation of \model{}}
\begin{figure}[!tbp]
\centering
\centerline{\includegraphics[width=\textwidth]{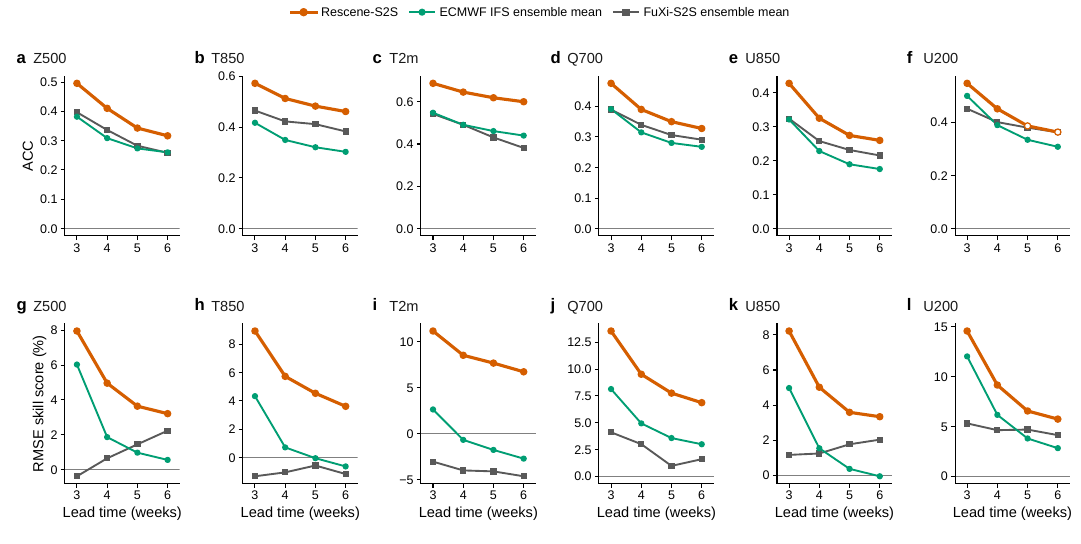}}
\caption{\textbf{Global skill of \model{}, the ECMWF IFS ensemble mean and the FuXi-S2S ensemble mean at weeks
3--6.} Top row
(\textbf{a}--\textbf{f}), global ACC; bottom row (\textbf{g}--\textbf{l}), RMSE skill score relative to climatology,
$100(1-\mathrm{RMSE}/\mathrm{RMSE}_{\mathrm{clim}})$; both against lead week for Z500, T850, T2m, Q700, U850 and U200
(columns, left to right), over the 91 IFS issue dates of 2022. Vermilion, \model{}; bluish green, IFS ensemble mean;
gray squares, FuXi-S2S ensemble mean (51 members). Filled vermilion markers: \model{} significantly better than both
under a paired bootstrap over dates (5{,}000 resamples, $p<0.05$); open: level with FuXi-S2S (U200 ACC at weeks 5 and
6). All 48 differences between \model{} and the IFS ensemble mean are significant.}
\label{fig:skill}
\end{figure}

We now evaluate the performance of \model{} on the test year. Table~\ref{tab:main} and Fig.~\ref{fig:skill} compare it
with the IFS ensemble mean on the 91 issue dates of 2022. \model{} is significantly better in all 48
variable--week--metric comparisons of global RMSE and ACC for Z500, 850-hPa temperature (T850), T2m, Q700 and 850-hPa
and 200-hPa zonal wind (U850, U200) ($p<0.01$). The ACC gains are largest for temperature, 0.14--0.16 at every lead. At
week 3, \model{} raises the global ACC from 0.382 to 0.496 for Z500, from 0.417 to 0.573 for T850, from 0.548 to 0.687
for T2m and from 0.391 to 0.475 for Q700, and it lowers the Z500 RMSE from 535 to 524\,m$^2$\,s$^{-2}$. At week 4, its
T2m RMSE is 1.68\,K against 1.85\,K. Notably, whereas the IFS T2m RMSE exceeds that of climatology from week 4 onward,
the RMSE of \model{} stays below climatology at every lead for all six variables. The advantage also extends to the
circulation: at week 3, the ACC is 0.427 against 0.321 for U850 and 0.547 against 0.500 for U200.

\begin{table}[!tbp]
\centering
\scriptsize
\setlength{\tabcolsep}{4pt}
\caption{\textbf{\model{} versus the FuXi-S2S 51-member ensemble mean and the ECMWF IFS extended-range 50-member
ensemble mean}, 91 IFS issue dates of 2022, weeks 3--6, for the six variables of all 48 comparisons. Bold: significantly
better than both (paired bootstrap over dates, 5{,}000 resamples, $p<0.05$); against the IFS ensemble mean, $p\le0.002$
in all 48 comparisons. Clim.: climatology RMSE. Last two columns: global ACC of the fusion of the slow clock with GridClock as the sole fast
clock and of the slow clock alone (all fusions fitted on 2020; not computed for U850 and U200, dashes).}
\label{tab:main}
\begin{adjustbox}{max width=\textwidth}
\begin{tabular}{llcccc|ccc|cc}
\toprule
 & & \multicolumn{4}{c|}{RMSE (global)} & \multicolumn{3}{c|}{ACC (global)} & \multicolumn{2}{c}{ACC, ablations} \\
Variable & Wk & \model & FuXi-S2S & IFS & Clim. & \model & FuXi-S2S & IFS & Slow + GridClock & Slow only \\
\midrule
Z500 (m$^2$\,s$^{-2}$) & 3 & \textbf{524} & 571 & 535 & 569 & \textbf{0.496} & 0.397 & 0.382 & 0.470 & 0.322 \\
 & 4 & \textbf{544} & 569 & 562 & 573 & \textbf{0.410} & 0.336 & 0.309 & 0.398 & 0.308 \\
 & 5 & \textbf{556} & 569 & 572 & 577 & \textbf{0.343} & 0.283 & 0.274 & 0.338 & 0.313 \\
 & 6 & \textbf{561} & 567 & 577 & 580 & \textbf{0.317} & 0.259 & 0.260 & 0.316 & 0.326 \\
\midrule
T850 (K) & 3 & \textbf{2.024} & 2.251 & 2.126 & 2.222 & \textbf{0.573} & 0.465 & 0.417 & 0.539 & 0.476 \\
 & 4 & \textbf{2.100} & 2.250 & 2.211 & 2.227 & \textbf{0.513} & 0.423 & 0.349 & 0.502 & 0.467 \\
 & 5 & \textbf{2.133} & 2.247 & 2.235 & 2.235 & \textbf{0.483} & 0.412 & 0.321 & 0.480 & 0.458 \\
 & 6 & \textbf{2.165} & 2.272 & 2.260 & 2.247 & \textbf{0.461} & 0.383 & 0.303 & 0.461 & 0.450 \\
\midrule
T2m (K) & 3 & \textbf{1.622} & 1.882 & 1.778 & 1.826 & \textbf{0.687} & 0.542 & 0.548 & 0.668 & 0.628 \\
 & 4 & \textbf{1.679} & 1.909 & 1.848 & 1.836 & \textbf{0.645} & 0.491 & 0.491 & 0.637 & 0.613 \\
 & 5 & \textbf{1.701} & 1.917 & 1.874 & 1.842 & \textbf{0.619} & 0.431 & 0.461 & 0.613 & 0.598 \\
 & 6 & \textbf{1.729} & 1.940 & 1.904 & 1.854 & \textbf{0.600} & 0.381 & 0.440 & 0.596 & 0.585 \\
\midrule
Q700 (g\,kg$^{-1}$) & 3 & \textbf{0.824} & 0.914 & 0.876 & 0.953 & \textbf{0.475} & 0.389 & 0.391 & 0.409 & 0.323 \\
 & 4 & \textbf{0.861} & 0.923 & 0.905 & 0.951 & \textbf{0.390} & 0.339 & 0.315 & 0.361 & 0.317 \\
 & 5 & \textbf{0.877} & 0.941 & 0.916 & 0.950 & \textbf{0.350} & 0.306 & 0.280 & 0.338 & 0.309 \\
 & 6 & \textbf{0.886} & 0.937 & 0.923 & 0.952 & \textbf{0.328} & 0.291 & 0.268 & 0.319 & 0.301 \\
\midrule
U850 (m\,s$^{-1}$) & 3 & \textbf{3.17} & 3.41 & 3.28 & 3.45 & \textbf{0.427} & 0.323 & 0.321 & -- & -- \\
 & 4 & \textbf{3.30} & 3.43 & 3.42 & 3.47 & \textbf{0.325} & 0.257 & 0.228 & -- & -- \\
 & 5 & \textbf{3.37} & 3.43 & 3.48 & 3.49 & \textbf{0.274} & 0.231 & 0.189 & -- & -- \\
 & 6 & \textbf{3.38} & 3.43 & 3.50 & 3.50 & \textbf{0.259} & 0.215 & 0.175 & -- & -- \\
\midrule
U200 (m\,s$^{-1}$) & 3 & \textbf{7.02} & 7.79 & 7.23 & 8.22 & \textbf{0.547} & 0.451 & 0.500 & -- & -- \\
 & 4 & \textbf{7.51} & 7.89 & 7.76 & 8.27 & \textbf{0.451} & 0.401 & 0.390 & -- & -- \\
 & 5 & \textbf{7.75} & 7.91 & 7.98 & 8.30 & 0.387 & 0.380 & 0.334 & -- & -- \\
 & 6 & \textbf{7.82} & 7.96 & 8.06 & 8.30 & 0.363 & 0.363 & 0.308 & -- & -- \\
\bottomrule
\end{tabular}
\end{adjustbox}
\end{table}

To evaluate \model{} relative to existing machine-learning models, we also compare it with FuXi-S2S, which we run
from its published weights with 51 members on the same issue dates and verify in the same way (Methods). The RMSE of
\model{} is lower in all 24 variable--week comparisons, and its ACC is higher in 22 ($p<0.05$), the two being level for
U200 at weeks 5 and 6 (Table~\ref{tab:main} and Fig.~\ref{fig:skill}). At week 3, the ACC of FuXi-S2S is 0.397 for
Z500, 0.465 for T850, 0.542 for T2m and 0.389 for Q700, against 0.496, 0.573, 0.687 and 0.475 for \model{}. In
addition, the RMSE of FuXi-S2S stays above that of climatology at every lead for T850 and T2m.

Over the NH extratropics, \model{} leads T850 and T2m in ACC at every week and Q700 at week 3. When the NH-mean anomaly
of each field is removed, so that the score measures the spatial pattern alone, it leads T2m at every week, T850 at
weeks 3--5 and Q700 at week 3 ($p<0.05$; \EDT{\ref{edtab:nh}}). This indicates that, for these variables, the
advantage of \model{} lies in the pattern of the anomalies as well as in their hemispheric mean. In summary, \model{}
outperforms both the operational dynamical ensemble and an established machine-learning model in global deterministic
skill at weeks 3--6.

\subsection{Probabilistic forecasts and decile extremes}
Next, we evaluate \model{} as a probabilistic forecast. Its 64 members are the fused mean plus the deviations of the
GridClock members (Methods). Without any rescaling, its spread/RMSE ratio on the validation years is 0.97--1.08 at
weeks 3--6 for all four variables (\EDT{\ref{edtab:prob}}), close to the value of 1 expected from a calibrated
ensemble. The amplitude of its anomalies also matches their skill: regressing the observed on the forecast anomaly at
weeks 3--4 on the 2022 issue dates gives a slope of 0.91--1.17, against 0.33--0.69 for the IFS ensemble mean, whose
anomalies are too large for their skill.

For decile events, in which the week-mean anomaly exceeds the 90th percentile of the 1979--2018 week means at that
grid point and season, \model{} achieves positive Brier skill for every variable and lead. Its Brier skill is
significantly higher than that of the 50-member IFS ensemble in all 16 cases ($p<0.001$), and over the NH it is also
higher in all 16 cases. Its area under the relative operating characteristic (ROC) curve is higher in 13 of 16 cases,
and its upper-tercile Brier skill and ROC area are higher in all 16 cases. Compared with the 51-member FuXi-S2S
ensemble, its decile Brier skill is higher in all 16 cases, significantly in 15 ($p<0.05$), and its upper-tercile
Brier skill is significantly higher in all 16 ($p<0.01$; \EDT{\ref{edtab:prob}}); for T850 and Q700, the decile Brier
skill of FuXi-S2S is negative at every lead. The ROC area of \model{} is higher than that of FuXi-S2S in 10 of 16
decile and 13 of 16 upper-tercile cases, including every case at weeks 3 and 4 and every T2m case; at weeks 5 and 6,
FuXi-S2S has the higher decile ROC area for Z500, T850 and Q700, a measure of discrimination that does not penalize
miscalibrated probabilities.

Furthermore, the ensemble identifies its most reliable forecasts. When each system ranks its forecasts of every grid
point and issue date by its own signal-to-noise ratio, the ensemble-mean anomaly divided by the ensemble spread, and
keeps the most confident fifth, \model{} has the sign of the week-3 anomaly right in 86.9\% of cases for Z500, 87.5\%
for T850, 94.4\% for T2m and 81.4\% for Q700, up from 62.7--74.0\% over all forecasts (\ED{\ref{edfig:windows}}). The
most confident fifth of the IFS ensemble reaches 74.9--87.1\% and that of FuXi-S2S 76.6--88.3\%. Over weeks 3--6, the
confident fifth of \model{} is right more often than that of both ensembles for every variable and lead, significantly
in 31 of the 32 comparisons ($p<0.05$). At week 3, its lead widens as the subset narrows: the most confident 5\% of its
T2m forecasts have the right sign in 99.0\% of cases, against 89.7\% for IFS and 91.8\% for FuXi-S2S. This result
demonstrates that the spread of \model{} can be used to identify windows of opportunity for confident subseasonal
forecasts.

\subsection{Spatial distribution of skill}
\begin{figure}[!tbp]
\centering
\centerline{\includegraphics[width=\textwidth]{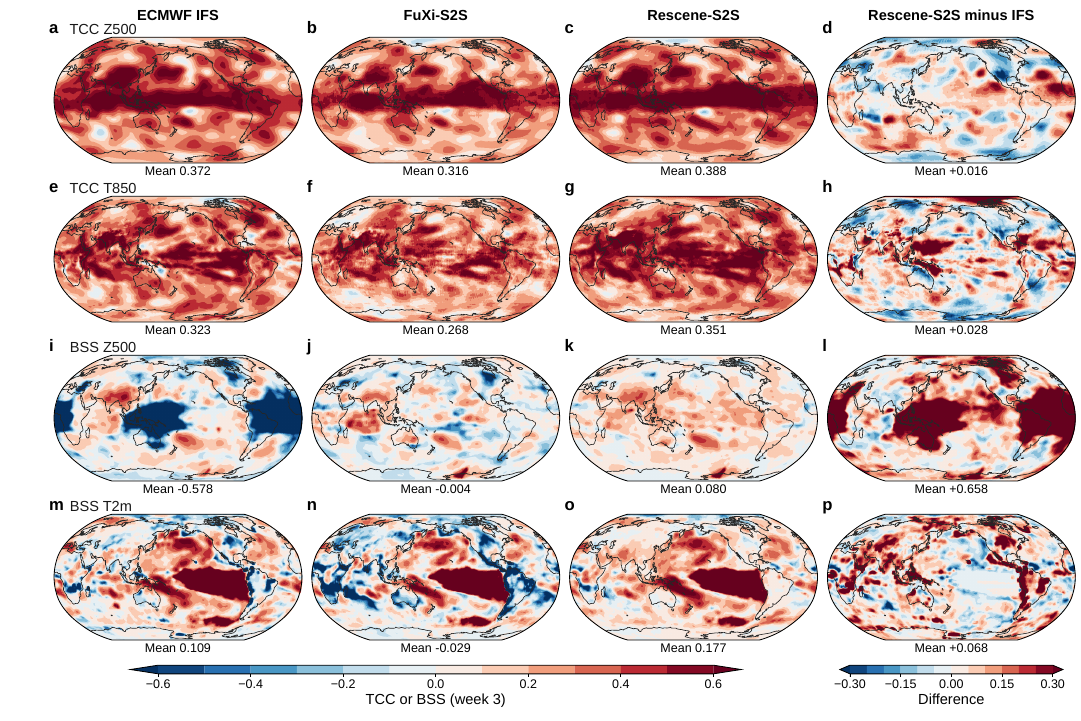}}
\caption{\textbf{Week-3 grid-point skill of the ECMWF IFS ensemble, FuXi-S2S and \model{}.} Temporal anomaly
correlation (TCC) of Z500 (\textbf{a}--\textbf{d}) and T850 (\textbf{e}--\textbf{h}), and Brier skill score (BSS) for
decile events ($>$90th percentile) of Z500 (\textbf{i}--\textbf{l}) and T2m (\textbf{m}--\textbf{p}), over the 91 IFS
issue dates of 2022. Columns: ECMWF IFS (TCC of the ensemble mean, BSS from 50 members), FuXi-S2S (TCC of the ensemble
mean, BSS from 51 members), \model{} (TCC of the ensemble mean, BSS from 64 members) and \model{} minus IFS. The BSS is computed from Brier scores smoothed over $3\times3$ grid cells. Robinson
projection; the area-weighted mean is printed in each panel.}
\label{fig:maps}
\end{figure}

Figure~\ref{fig:maps} shows where the skill comes from. \model{} achieves a positive week-3 decile Brier skill score
(BSS) for Z500 nearly everywhere (area mean 0.080 against $-0.578$ for the IFS ensemble and $-0.004$ for FuXi-S2S)
and removes the large negative-skill regions of the IFS ensemble over the tropical Indian Ocean, the Maritime
Continent, South America and the tropical Atlantic. For T2m, the area mean is 0.177 against 0.109 for IFS and $-0.029$
for FuXi-S2S. Its week-3 temporal anomaly correlation (TCC) exceeds that of both ensembles in the area mean for Z500
(0.388 against 0.372 for IFS and 0.316 for FuXi-S2S), with gains over parts of the North Pacific, and for T850 (0.351
against 0.323 and 0.268), with gains over the tropical western Pacific. Across variables, \model{}
exceeds the IFS ensemble in area-mean TCC at week 3 for Z500, T850, Q700 (0.288 against 0.279), U850 (0.313 against
0.289) and U200 (0.409 against 0.383), and at week 4 for Z500, T850 and U200 (\EDT{\ref{edtab:tcc}}).

\subsection{Contribution of each clock: ablation study}
To quantify the contribution of each clock, we conduct an ablation study in which clocks are removed from the fusion,
with every fusion fitted on the 2020 validation initializations (\EDT{\ref{edtab:ablation}}). Every step from the
slow clock alone to the full system improves week-3 skill on the 2022 test dates. Without a fast clock, the week-3 ACC
is 0.322 for Z500 and 0.323 for Q700, below the 0.382 and 0.391 of the IFS ensemble mean. Adding GridClock lifts them
to 0.470 and 0.409 (Table~\ref{tab:main}). The two fast clocks contribute different skill. When fused with the slow
clock, \ltname{} is stronger for T850 (week-3 ACC 0.558 against 0.539) and Q700 (0.466 against 0.409), GridClock is
stronger for Z500 (0.470 against 0.428), and the two are level for T2m (0.668). Fusing both gives the best week-3 ACC
and RMSE for all four variables. Notably, \ltname{} turns the week-3 Z500 RMSE of the GridClock system,
531\,m$^2$\,s$^{-2}$ against 535\,m$^2$\,s$^{-2}$ for the IFS ensemble mean ($p=0.36$), into a significant gain
(524\,m$^2$\,s$^{-2}$), and it raises the grid-point TCC by up to 0.08 (\EDT{\ref{edtab:tcc}}). These results highlight
the complementary roles of the two fast clocks: GridClock contributes more to the circulation, and \ltname{} more to
temperature and humidity at 850 and 700\,hPa.

\subsection{Prediction of 2022 extremes}
\begin{figure}[!tbp]
\centering
\centerline{\includegraphics[width=\textwidth]{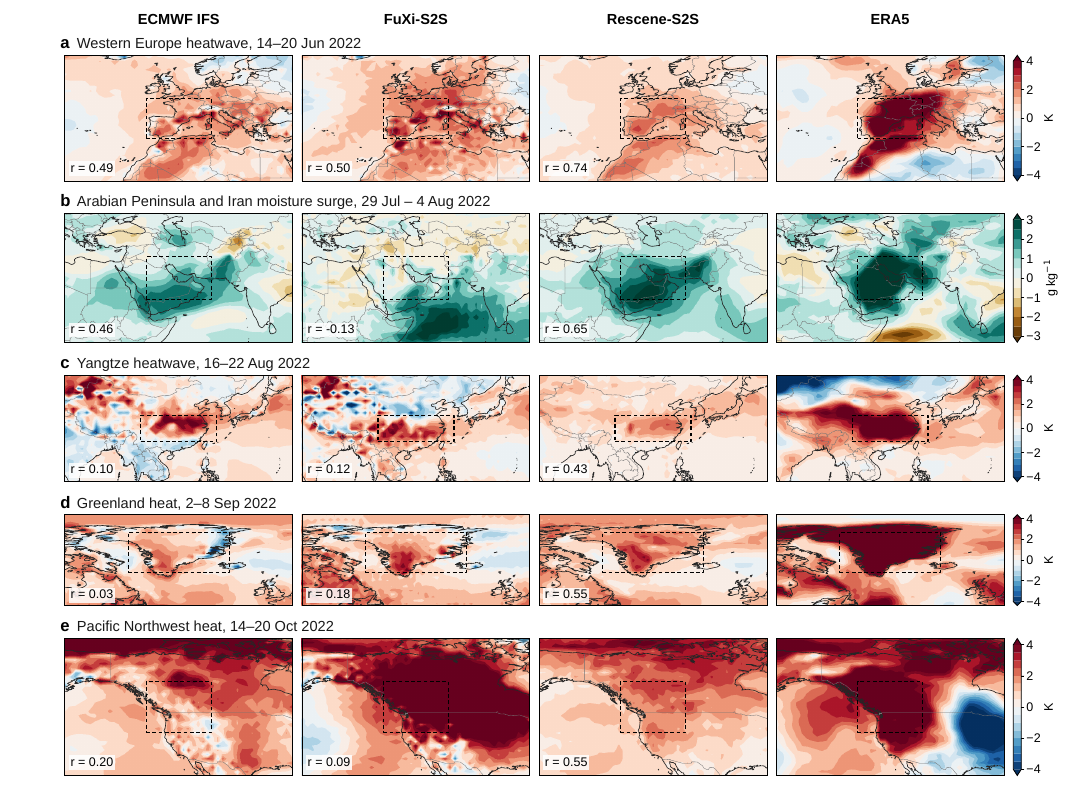}}
\caption{\textbf{Week-3 forecasts of five 2022 extremes.} \textbf{a}, Western Europe heatwave (T2m; issued 30 May
2022 for 14--20 June). \textbf{b}, Moisture surge over the Arabian Peninsula and Iran (Q700; issued 14 July for 29 July
-- 4 August). \textbf{c}, Yangtze heatwave (T2m; issued 1 August for 16--22 August). \textbf{d}, Greenland heat (T2m;
issued 18 August for 2--8 September). \textbf{e}, Pacific Northwest heat (T2m; issued 29 September for 14--20 October).
Columns: ECMWF IFS ensemble mean, FuXi-S2S ensemble mean (51 members), \model{} and ERA5, as week-mean anomalies in physical units (K or g\,kg$^{-1}$) at
each event's peak week, the target week with the largest observed box-mean anomaly. Each map region is the event box
(dashed) extended by 15$^\circ$ of latitude and 25$^\circ$ of longitude on each side; each forecast panel gives its centered pattern
correlation $r$ over the map region (regional mean removed). Color scales span $\pm4$\,K for T2m and
$\pm3$\,g\,kg$^{-1}$ for Q700.}
\label{fig:cases}
\end{figure}

We next present the forecasts of five extremes of 2022 in five regions three to four weeks ahead
(Fig.~\ref{fig:cases}): the Western Europe heatwave of June, the moisture surge over the Arabian Peninsula and Iran in
late July and early August, the Yangtze heatwave of July and August, the Greenland heat of early September and the
Pacific Northwest heat of October. Each row of Fig.~\ref{fig:cases} shows the week-3 forecast of the event's peak
week, the target week with the largest observed anomaly in the event box. Each forecast panel gives the centered
pattern correlation $r$ over the map region. Because the regional mean is removed, $r$ measures where the anomaly sits
rather than its size. At these peak weeks, the pattern correlation of the FuXi-S2S ensemble mean is 0.50, $-0.13$,
0.12, 0.18 and 0.09 for the five events in order, and its cRMSE is 1.51\,K, 1.75\,g\,kg$^{-1}$, 2.11\,K, 2.62\,K and
3.55\,K, both worse than those of \model{} in every event.

For instance, for the Western Europe heatwave (Fig.~\ref{fig:cases}a), the forecast issued on 30 May 2022 for 14--20
June has $r=0.74$, against 0.49 for the IFS ensemble mean, a centered RMSE (cRMSE) of 1.38\,K against 1.52\,K and a
box-mean T2m anomaly of $+1.70$\,K against $+1.47$\,K, with $+4.57$\,K observed. For the moisture surge over the
Arabian Peninsula and Iran (Fig.~\ref{fig:cases}b), the period of the late-July floods in the United Arab Emirates and
Iran, the forecast issued on 14 July for 29 July -- 4 August centers the moisture over the peninsula and the Gulf
inside the event box, whereas the IFS ensemble mean places its maximum along the southern rim of the box and FuXi-S2S
places it over the Arabian Sea, south of the box. Its box-mean
Q700 anomaly is $+2.11$\,g\,kg$^{-1}$, against $+1.34$\,g\,kg$^{-1}$ for IFS and $+3.17$\,g\,kg$^{-1}$ observed, with
$r=0.65$ against 0.46 and a cRMSE of 1.00 against 1.17\,g\,kg$^{-1}$. Similarly, for the Yangtze heatwave
(Fig.~\ref{fig:cases}c), with $+4.31$\,K observed in the box, the forecast issued on 1 August for 16--22 August keeps
the heat along the Yangtze valley with $r=0.43$. In contrast, the IFS and FuXi-S2S ensemble means carry grid-scale noise over the
Tibetan Plateau and western China and are nearly uncorrelated with the observed pattern ($r=0.10$ and 0.12); the cRMSE falls from
2.06 to 1.62\,K. For the Greenland heat of the early-September melt event (Fig.~\ref{fig:cases}d), the forecast issued
on 18 August for 2--8 September warms western and southern Greenland with $r=0.55$, against 0.03 for an IFS ensemble
mean with cold anomalies along the east coast. Its box-mean anomaly is $+1.73$\,K against $+0.79$\,K, with $+7.21$\,K
observed, and its cRMSE is 2.28 against 2.73\,K. Lastly, for the Pacific Northwest heat (Fig.~\ref{fig:cases}e), the
forecast issued on 29 September for 14--20 October warms the whole event box with $r=0.55$, against 0.20 for an IFS
ensemble mean with cold patches inside the box and 0.09 for a FuXi-S2S ensemble mean that warms the whole of western
and central North America, including the central United States, where ERA5 is cold. Its box-mean anomaly is $+2.03$\,K against $+1.59$\,K, with $+5.60$\,K
observed, and its cRMSE is 2.43 against 2.83\,K.

The 64-member ensemble carries the same placement in probability at the peak weeks (\ED{\ref{edfig:caseprob}}). Its
box Brier scores for the five events in order are 0.398, 0.144, 0.403, 0.401 and 0.379, lower in every event than the
0.427, 0.304, 0.418, 0.503 and 0.406 of the 50 IFS members, and against 0.691, 0.657, 0.771, 0.600 and 0.783 for
climatology. The largest gain is for the moisture surge (0.144 against 0.304).

The placement also extends beyond the peak weeks. Over every week-3 and week-4 forecast whose target week overlaps an
event, 84 in all (\ED{\ref{edfig:casepattern}}), \model{} has the higher pattern correlation in 72 and the lower cRMSE
in 78 against the IFS ensemble mean, and in 64 and 76 against the FuXi-S2S ensemble mean (\ED{\ref{edfig:casepattern}}c,d). Its mean pattern correlation is 0.48 against 0.32 for the Western Europe heatwave (higher in 9 of 10 forecasts,
lower cRMSE in all 10), 0.52 against 0.46 for the moisture surge (9 of 14 for both), 0.34 against 0.16 for the Yangtze
heatwave (higher in 29 of 30, lower cRMSE in all 30), 0.54 against 0.19 for the Greenland heat (9 of 10 and 10 of 10)
and 0.37 against 0.12 for the Pacific Northwest heat (16 of 20 and 19 of 20), where the box-mean amplitude of
\model{} is also larger (0.50 of the observed, against 0.41).

The skill of these forecasts is not confined to the event regions. At the peak weeks of all five events, the global
ACC of \model{} is the highest of the three systems for each of the four variables. For the Western Europe heatwave,
the forecast issued on 30 May has a global ACC of 0.64 for T850, 0.67 for T2m and 0.49 for Q700, against 0.40, 0.55
and 0.34 for the IFS ensemble mean and 0.52, 0.47 and 0.34 for the FuXi-S2S ensemble mean, and its pattern correlation
over the map region is 0.75, 0.74 and 0.43, against 0.37, 0.49 and 0.21 for IFS and 0.43, 0.50 and 0.03 for FuXi-S2S
(\ED{\ref{edfig:global}}). Overall, these cases demonstrate that \model{} places
the anomalies of regional extremes more accurately than the IFS and FuXi-S2S ensembles three to four weeks ahead.

\subsection{Stratospheric memory of the slow clock}
We further examine the slow clock, which carries the leads beyond week 4. Against persistence, its forecasts of the
stratospheric quasi-biennial oscillation (QBO) and polar-vortex indices keep, and in places widen, their advantage out
to week 6 (\ED{\ref{edfig:strat}}a). In contrast, its correlations with the tropospheric annular-mode,
Pacific--North American and North Atlantic Oscillation indices stay below 0.13 at weeks 3 and 6. A 13-level polar-cap
profile places the loss of skill at the tropopause (\ED{\ref{edfig:strat}}b). Against climatology, damped persistence
and a linear inverse model, the slow clock alone is better at every lead for T2m and Z500 on the full 2021--2022 test
set (Supplementary Table~2). At week 3, its NH ACC is 0.478 for T2m and 0.423 for Z500, against 0.346 and 0.372 for
the linear inverse model and 0.329 and 0.295 for persistence. Its ranked probability skill score is positive at every
lead for both variables, whereas those of both baselines are negative.

\subsection{Sources of skill in the initial state}
Lastly, to trace the skill to the initial state, we conduct initial-information denial experiments. In each
experiment, one region of the initial state is replaced with climatology in every component, and \model{} is rerun
end to end on the 91 issue dates of 2022 with the fusion weights fixed (\ED{\ref{edfig:denial}}; Methods). A control
run through the same code reproduces the global and NH ACC of the main forecast to within 0.008. The NH extratropical
state, below 100\,hPa and north of 20$^\circ$\,N, carries most of the week-3 skill: without it, the week-3 NH ACC falls
by 33\% for Z500, 51\% for T850 and 70\% for Q700. The tropical state, between 20$^\circ$\,S and 20$^\circ$\,N,
supplies 18\% of the week-3 and 11\% of the week-4 NH Z500 ACC ($p<0.001$), reflecting the extratropical response to
the tropics.

At weeks 5 and 6, the sources separate. With the NH-mean anomaly removed from forecast and observation, the
pattern-only NH ACC of Z500, 0.131 at week 5 and 0.104 at week 6, falls to 0.085 and 0.074 without the tropical state
and to 0.101 and 0.072 without sea surface temperature ($p\le0.004$). In contrast, it stays at 0.134 and 0.105
without the NH extratropical state and at 0.130 and 0.103 without the stratosphere (\ED{\ref{edfig:denial}}i). The NH
extratropical state instead sets the hemispheric-mean anomaly of 2022: without it, the week-5 NH-mean Z500 anomaly of
the forecasts falls from 145 to 76\,m$^2$\,s$^{-2}$, against 167\,m$^2$\,s$^{-2}$ in ERA5 (\ED{\ref{edfig:denial}}j).
Similarly, sea surface temperature carries the NH T2m pattern at these leads; without it, the pattern-only ACC falls
from 0.298 and 0.261 to 0.243 and 0.209 ($p<0.001$), whereas no other region removes more than 9\%
(\ED{\ref{edfig:denial}}k). Replacing the 50- and 100-hPa state changes the NH Z500 ACC by less than 2\% at every lead;
its cost for Q700 at weeks 5 and 6 (36 and 39\% of the NH ACC) lies in the hemispheric-mean anomaly alone and comes from
\ltname{} (Methods). These results indicate that \model{} draws its skill from recognized sources of subseasonal
predictability\cite{vitart2017}: the extratropical initial state at week 3, and the tropical atmosphere and the ocean
at weeks 5--6.
\section{Discussion}

In this study, we developed a model named \model{}, capable of forecasting the week-3 to week-6 mean anomalies of the
global atmosphere as a 64-member ensemble. We first identified two bottlenecks that cap compact data-driven models at
week 3: the week-2 bottleneck, in which a model jumping between week means cannot learn the synoptic evolution of week
2 from about 600 independent weeks, and the compression bottleneck, in which a daily integrator in a compressed latent
space inherits a day-1 Z500 error of 194--220\,m$^2$\,s$^{-2}$. Importantly, \model{} removes both by assigning each
part of the signal to the clock that can learn it. The slow clock jumps between week means and carries the trend,
boundary-forced and stratospheric signal, whereas the fast clocks step the grid, reach a day-1 Z500 error of
81\,m$^2$\,s$^{-2}$ and carry the synoptic evolution of weeks 1--4. Comparisons with the operational ECMWF ensemble
revealed that \model{} is significantly better than its ensemble mean in all 48 global comparisons. Specifically, it
raises the week-3 global ACC from 0.382 to 0.496 for Z500 and from 0.548 to 0.687 for T2m, and its RMSE stays below that
of climatology at every lead for all six variables. It also has a lower RMSE than FuXi-S2S, trained on 72 years, for
every variable and lead.

Moreover, our study provided insights into the sources of this skill through ablation and initial-information denial
experiments. The ablation study showed that the two fast clocks are complementary and that fusing both gives the best
week-3 skill for all four variables. The denial experiments showed that the NH extratropical state carries most of the
week-3 skill, whereas the tropical atmosphere and sea surface temperature set the spatial pattern of weeks 5--6. These
findings not only explain the performance of \model{} but also demonstrate that a data-driven S2S model can draw its
skill from the same sources that underlie the physical understanding of subseasonal predictability.

The multi-clock structure itself comes from Rescene\cite{rescene}, which separates a slow clock from the weather that a
frozen model supplies and thereby keeps century-long climate runs stable; \model{} shows that the same separation
lifts skill at the subseasonal range when the fast clocks are learned on the grid. Generative training is another key
ingredient. GenCast\cite{gencast} showed that a generative model yields calibrated
ensembles in the medium range, and AIFS-CRPS\cite{aifscrps} that training with the CRPS, a proper score, does so as
well. GridClock follows the CRPS route at a far smaller scale and removes the plateau of deterministic daily
integrators at S2S leads: the week-2 Z500 NH ACC is 0.491 for the best deterministic latent integrator, 0.501 for its
stochastic counterpart of the same size and 0.644 for GridClock. Training a generator with a proper score lets each
member stay sharp and leaves the averaging to the ensemble, whereas a regression must learn how much to blur at every
lead from limited data. The fused ensemble is consistent with this picture: its spread matches its error on the
validation years without rescaling, and the amplitude of its anomalies matches their skill (regression slope of the
observed on the forecast anomaly 0.91--1.17), whereas the IFS ensemble-mean anomalies are too large for their skill
(slopes 0.33--0.69). In addition, the slow clock adopts the iterative masked generation of MaskGIT\cite{maskgit} in a
geophysical latent space to forecast the ocean jointly with the atmosphere, and \ltname{} brings to the S2S range the
two-stage StepsNet of Sonny\cite{sonny}, which models large-scale dynamics on a narrow path before a full-width
thermodynamic path and is competitive in the medium range when trained on a single graphics processing unit (GPU).

Machine-learning S2S systems have so far scaled a single autoregressive model at daily or sub-daily steps on long
records\cite{fuxis2s,tianquan,fengwuw2s,aifssubs}, or, in OmniCast\cite{omnicast}, a masked latent diffusion model
across time scales. In contrast, \model{} separates the clocks and steps the fast clocks on the grid rather than in a
compressed latent space. This design lets a compact model trained on 40 years of ERA5, with no external weather model,
reach its skill at a small cost: about 83 A40 GPU-hours to train GridClock, about 65 for \ltname{} and one minute for a
64-member, 42-day GridClock forecast (Supplementary Table~1).

In conclusion, \model{} presents a significant advancement in data-driven subseasonal forecasting. By combining a slow
clock for week means with fast clocks for short-range dynamics, it provides not only higher accuracy than the
operational ECMWF ensemble mean and FuXi-S2S but also an understanding of the sources of subseasonal skill. The
continued refinement and expansion of this approach, beginning with precipitation, which requires a new output, hold
great potential for improving subseasonal forecasts for agriculture, energy and disaster management.

\section{Methods}

\subsection{ERA5 reanalysis data}
ERA5\cite{era5} is the fifth generation of the global atmospheric reanalysis produced by ECMWF. It combines a
numerical weather prediction model with observations through four-dimensional variational data assimilation and
provides hourly estimates of atmospheric, land and oceanic variables on a 0.25$^\circ$ grid. In this study, ERA5 serves
three purposes: it is the training data of every network, the initial state of every forecast and the observation
against which all forecasts are verified. We use ERA5 for 1979--2022 on a 1.5$^\circ$ latitude--longitude grid
($H{=}120$ latitudes from 88.5$^\circ$\,S to 90$^\circ$\,N and $W{=}240$ longitudes).

\subsection{Input data preparation}
The state of \model{} holds 70 variables. Five upper-air variables, namely geopotential, temperature, zonal and
meridional wind and specific humidity, on 13 pressure levels (50, 100, 150, 200, 250, 300, 400, 500, 600, 700, 850,
925 and 1000\,hPa) give 65 channels; T2m, the 10-m zonal and meridional winds and mean sea-level pressure add four
surface channels; and SST is the 70th. Each variable is averaged over the states at 00, 06, 12 and 18\,UTC to give a
daily mean. For each grid point and day of year, the mean $\mu$ and standard deviation $\sigma$ of 1979--2018 within a
$\pm15$-day window define the climatology, and every field $x$ is converted to a standardized anomaly
$(x-\mu)/\sigma$. The week-$k$ mean is the average of the seven daily anomalies of week $k$ after the issue date
(Problem formulation). Anomalies in physical units, used for RMSE and case studies, are recovered by multiplying by
$\sigma$.

The data are split into a training period (1979--2018; 14{,}610 days), a validation period (2019--2020; the fusion
weights use the 122 initializations of 2020) and a test period (2022). All selection (checkpoints, spectral cut-offs,
fusion weights) uses the validation period, and the 2022 test period is scored once. The slow-clock diagnostics use
every third day of 2021--2022. Two components use additional preparation. For the slow clock, SST is standardized
against a rolling 20-year climatology, which removes the warming trend (Slow clock). \ltname{} uses the instantaneous
00 and 12\,UTC states on a $121\times240$ grid that includes the poles, with vertical velocity added (82 prognostic
channels), together with SST, the land--sea mask, orography and top-of-atmosphere insolation as forcing; its forecasts
are converted to the standardized anomalies above.

\subsection{Benchmark forecast data}
The operational benchmark is the 50-member ECMWF IFS extended-range ensemble from the WeatherBench2
archive\cite{wb2}. It is issued twice a week, on Mondays and Thursdays, with lead times up to 46 days on a 1.5$^\circ$
grid. We use its week-mean fields on the 91 issue dates of 2022: the ensemble mean for deterministic metrics and all
50 members for probabilistic metrics. IFS anomalies are computed against our ERA5 climatology exactly as ours, and
neither system is calibrated with its own reforecasts. For comparison with a machine-learning model, we generate
FuXi-S2S\cite{fuxis2s} forecasts from its published weights on the same 91 issue dates: 51 members, each a 42-day
daily trajectory from ERA5 initial conditions, whose week means are converted to standardized anomalies in the same
way. Climatology, the zero-anomaly forecast, is the reference of the skill scores.

\subsection{Problem formulation}
Let the standardized daily-mean anomaly state at day $t$ be $\vb{X}_t\in\mathbb{R}^{V\times H\times W}$, with $V{=}70$
(69 atmospheric variables and SST). The week-$k$ mean anomaly is
$\vb{Y}_{t,k}=\tfrac{1}{7}\sum_{d=7(k-1)+1}^{7k}\vb{X}_{t+d}$. \model{} produces the forecast
\begin{equation}
\hat{\vb{Y}}_{t,3:6}=f_\Theta\big(\vb{X}_t,\ \vb{X}_t-\vb{X}_{t-1},\ \vb{S}_t\big)
\end{equation}
and an $M$-member ensemble $\{\hat{\vb{Y}}^{(m)}_{t,3:6}\}_{m=1}^{M}$, where $\Theta$ are the network parameters and
$\vb{S}_t$ are slow predictors (latent and SST principal components) of the initial state. The configuration of every
component is listed in Supplementary Table~1.

\subsection{Slow clock}
A variational autoencoder compresses high-dimensional fields into a low-dimensional latent space in which a generative
model can be trained efficiently. Our convolutional variational autoencoder (GeoVAE, 53.1 million parameters) uses
geocyclic (cyclic longitudinal and across-pole) padding\cite{karina} and maps the 69 atmospheric channels of each daily
or weekly field to a latent $\vb{z}\in\mathbb{R}^{512\times8\times15}$, a 32-fold compression. It is trained with a
mean-squared-error and Kullback--Leibler loss ($\beta{=}5\times10^{-5}$) on the 14{,}610 days of 1979--2018 and then
frozen. SST enters the slow clock on the latent grid. It is standardized against a rolling 20-year climatology, which
removes the warming trend, and the week-mean SST of each of the $8\times15$ token cells is projected on the eight
leading empirical orthogonal functions (EOFs) of that cell (fitted on 1979--2018) and appended to the latent frame as
eight ocean channels.

MaskGIT\cite{maskgit} was initially proposed for image generation: it represents an image as a set of tokens and
generates them over a few steps by predicting masked tokens in parallel. Following this idea, MaskGen (2.29 million
parameters; width 192, depth 4, three-dimensional rotary position embeddings\cite{rope}, adaptive layer normalization
(adaLN)-single conditioning\cite{dit}) treats the week-0 to week-6 latent frames as a token sequence, keeps the frame
of the week ending at $t$ visible, and generates the remaining frames by eight-step random-order unmasking at
temperature 1.8, so that the ocean is forecast jointly with the atmosphere. Each latent token is modeled as a Gaussian
$\mathcal{N}(\mu,\sigma^2)$ trained with the closed-form CRPS
\begin{equation}
\mathrm{CRPS}\big(\mathcal{N}(\mu,\sigma^2),y\big)=\sigma\Big[\tilde y\big(2\Phi(\tilde y)-1\big)+2\varphi(\tilde
y)-\tfrac{1}{\sqrt{\pi}}\Big],\quad \tilde y=\tfrac{y-\mu}{\sigma},
\end{equation}
on the 7{,}290 weekly cases of 1979--2018, where $\Phi$ and $\varphi$ are the cumulative distribution and density
functions of the standard normal distribution. The loss weights the atmospheric channels by 0.9 and the ocean channels
by 0.1. We draw 64 members. Each decoded member is spectrally spliced: its zonal wavenumbers up to a
validation-selected cut-off are kept and higher wavenumbers are replaced by the mean residual of 30 same-season training
weeks, which removes small-scale noise without damping the planetary-scale signal.

\subsection{GridClock}
The vision transformer (ViT)\cite{vit} was initially proposed for image recognition: it splits an image into patches
and processes them as tokens with self-attention. In this study, we use it to step the atmospheric state. GridClock
advances the full grid state,
\begin{equation}
\vb{X}_{t+1}=\vb{X}_t+h_\theta\big(\vb{X}_t,\ \vb{X}_t-\vb{X}_{t-1},\ \vb{\xi},\ \vb{\eta}\mid \mathrm{doy}\big),
\end{equation}
where doy is the day of year. The state, its one-day tendency and an 8-channel noise field $\vb{\xi}$ (standard normal
on a $15\times30$ grid, bilinearly upsampled) are embedded by a $4\times4$ strided convolution into 1{,}800 tokens of
width 576. Unlike latent integrators, GridClock sees the full-resolution state at every step, which removes the
compression bottleneck. Twenty-four transformer blocks\cite{vit} (8 heads, SwiGLU, RMSNorm with QK-normalization, the
three-dimensional rotary embeddings of MaskGen with a single time frame over the $30\times60$ token grid) are modulated
by adaLN from a conditioning vector
$\vb{c}=\mathrm{MLP}\big([\sin\omega,\cos\omega,\sin2\omega,\cos2\omega,\vb{\eta}]\big)$, where $\omega$ is the phase of
the day of year and $\vb{\eta}\sim\mathcal{N}(\vb{0},\vb{I}_{16})$ is a member-specific noise vector. Together with
$\vb{\xi}$, $\vb{\eta}$ makes every member a distinct, sharp trajectory. Instead of a linear patch decoder, GridClock
projects each token to a $4\times4\times64$ block, unpatches to a 64-channel field and refines it with two $3\times3$
convolutions with geocyclic padding\cite{karina}, the last zero-initialized so that training starts from persistence.

GridClock is trained on every day of 1979--2018 with the fair CRPS over two members on unrolled rollouts growing from
one to eight days, in four stages: 16 epochs at 12 blocks with a linear patch decoder, 8 epochs with the convolutional
head, 6 epochs after growth to 24 blocks, and a final 2-epoch fine-tuning on eight-day rollouts at a learning rate of
$5\times10^{-5}$. The growth appends blocks whose output projections are zero-initialized, so that the deeper network
starts from the function of the shallower one (99.3 million parameters). For S2S forecasts, GridClock is rolled out
daily for 42 days with 64 members.

\subsection{\ltname}
\ltname{} advances the 82 prognostic channels of the 1.5$^\circ$ state (121$\times$240 grid with poles; 13 pressure
levels of geopotential, winds, vertical velocity, temperature and specific humidity, and four surface fields) by 12\,h,
\begin{equation}
\vb{X}_{t+12\mathrm{h}}=\vb{X}_t+h_\phi\big(\vb{X}_{t-12\mathrm{h}},\ \vb{X}_t,\ \vb{s},\ \vb{c},\ \vb{I}\big),
\end{equation}
given SST $\vb{s}$, land--sea mask and orography $\vb{c}$, and analytically computed top-of-atmosphere insolation
$\vb{I}$ at $t$, $t+6$\,h and $t+12$\,h. It follows the two-stage StepsNet design of Sonny\cite{sonny}, which separates
the dynamical and thermodynamic parts of the state. Full-resolution convolutional stems with geocyclic
padding\cite{karina} embed the dynamical channels (geopotential, mean sea-level pressure, winds) and the thermodynamic
channels (temperature, humidity) separately into $2\times2$ patch tokens ($61\times120$). Step~1 processes the dynamics
tokens (width 384, six blocks); Step~2 concatenates the thermodynamic tokens and processes both (width 768, six
blocks). Each block uses adaLN, global attention with two-dimensional rotary embeddings whose longitude frequencies are
integer harmonics, a SwiGLU MLP and dropout. A convolutional head with a full-resolution skip predicts the normalized
12\,h tendency (68.9 million parameters).

\ltname{} is trained on the 00/12\,UTC states of 1979--2018 with Muon\cite{muon} in three stages: latitude-weighted
RMSE (30 epochs); the fair CRPS over two Monte Carlo dropout members (5 epochs); and rollout fine-tuning with the fair
CRPS on unrolled 1--3-day rollouts (one epoch, 2007--2018). Three fine-tuned checkpoints with six dropout members each
form an 18-member deep ensemble. For S2S forecasts, the SST anomaly of the initial state is persisted on the seasonal
climatology, the model is rolled out for 56 steps (28 days), and the week means of its 12-hourly states are converted
to the anomaly frame of the other clocks.

\subsection{Training objective}
A proper score such as the CRPS rewards ensemble members that are individually sharp and collectively calibrated, and
its fair version\cite{ferro2014} removes the bias due to finite ensemble size. GridClock is trained with the fair CRPS
over $M$ members on unrolled rollouts of $K$ days,
\begin{equation}
\mathcal{L}=\frac{1}{K}\sum_{k=1}^{K}\Big\langle \frac{1}{M}\sum_{m=1}^{M}\big|\vb{X}^{(m)}_{t+k}-\vb{X}_{t+k}\big|
-\frac{1}{2M(M-1)}\sum_{m\neq m'}\big|\vb{X}^{(m)}_{t+k}-\vb{X}^{(m')}_{t+k}\big|\Big\rangle_{\cos\phi},
\end{equation}
where $\langle\cdot\rangle_{\cos\phi}$ is the latitude-weighted mean over grid points and variables. The first term
rewards members close to the observed state, and the second rewards spread among members, so that the loss is
minimized by an ensemble that is both accurate and calibrated. \ltname{} uses the same fair CRPS over two dropout
members with $K\le3$ days after an RMSE pre-training stage.

\subsection{Multi-clock fusion}
For target week $k$, the candidates $\vb{C}_{jk}$ are the spliced MaskGen ensemble means at six cut-offs, a
latent-EOF regression (a two-layer perceptron with a Gaussian head, trained with the closed-form CRPS, that predicts
the 150 leading EOF coefficients of each target week mean from the initial-state predictors $\vb{S}_t$), the 30-, 90-
and 365-day trailing means and the week-1 to week-$\min(4,k)$ ensemble means of GridClock and \ltname{}. The fused
forecast is
\begin{equation}
\hat{\vb{Y}}_{t,k}=g_k\sum_j w_{jk}\,\vb{C}_{jk}/s_{jk},
\end{equation}
where $s_{jk}$ is the validation root-mean-square of candidate $j$, the weights $w_{jk}\in\{-0.6,\dots,2.0\}$ (step
0.1) are chosen by coordinate ascent on the mean global ACC over the 122 validation initializations of 2020, and the
gain $g_k$ is a least-squares fit. All choices are made once on validation and applied unchanged to test. Ensemble
members are the fused mean plus each GridClock member's deviation from the GridClock ensemble mean.

\subsection{Fast-clock variants and ablations}
The fast-clock variants of Fig.~\ref{fig:bottleneck} and \EDT{\ref{edtab:variants}} are scored by the NH ACC of week
means on the 244 validation initializations of 2019--2020 (\ltname{}: the 122 initializations of 2020). The
weekly-jump generator is scored on its own frames; the latent integrators step the GeoVAE latent by one day,
deterministically with a mean-squared-error loss or stochastically with the fair CRPS. The day-1 errors of
Fig.~\ref{fig:bottleneck}e are those of the stochastic latent integrators on the $8\times15$ GeoVAE latent and on the
$256\times16\times30$ latent of a second GeoVAE (about 29 million parameters, a 16-fold compression), computed from
16-member ensemble means on every twelfth validation day. The ablations of \EDT{\ref{edtab:ablation}} and of the last
two columns of Table~\ref{tab:main} remove clocks from the fusion: the slow clock alone (64 members, same fusion), the
slow clock with GridClock, the slow clock with \ltname{}, and the full system, each fusion fitted on the 2020
validation initializations.

\subsection{Forecast evaluation}
In this study, the performance of the forecasts is assessed with deterministic and probabilistic metrics. Let
$\hat y_{n,i}$ and $y_{n,i}$ be the forecast and observed week-mean anomalies at grid point $i$ on issue date $n$
($n=1,\dots,N$), and let $w_i=\cos\phi_i/\sum_j\cos\phi_j$ be the latitude weight of grid point $i$. The RMSE and the
ACC are
\begin{equation}
\mathrm{RMSE}=\sqrt{\frac{1}{N}\sum_{n=1}^{N}\sum_i w_i\big(\hat y_{n,i}-y_{n,i}\big)^2},\qquad
\mathrm{ACC}=\frac{1}{N}\sum_{n=1}^{N}\frac{\sum_i w_i\,\hat y_{n,i}\,y_{n,i}}{\sqrt{\sum_i w_i\,\hat y_{n,i}^2\,\sum_i
w_i\,y_{n,i}^2}}.
\end{equation}
The RMSE is reported in physical units together with the RMSE of climatology, and a lower value indicates a more
accurate forecast. The ACC is the uncentered spatial correlation of forecast and observed anomalies on each date,
averaged over dates; it equals 1 for a perfect pattern and is near 0 for a forecast without skill. The ACC is global
unless stated; the NH ACC is restricted to 20--80$^\circ$\,N, and the pattern-only ACC additionally removes the NH-mean
anomaly of each field before correlating. The TCC at grid point $i$ is the correlation over issue dates,
\begin{equation}
\mathrm{TCC}_i=\frac{\sum_n\big(\hat y_{n,i}-\bar{\hat y}_i\big)\big(y_{n,i}-\bar y_i\big)}{\sqrt{\sum_n\big(\hat
y_{n,i}-\bar{\hat y}_i\big)^2\sum_n\big(y_{n,i}-\bar y_i\big)^2}},
\end{equation}
where the bars denote means over issue dates. The RMSE skill score of Fig.~\ref{fig:skill} is
$100(1-\mathrm{RMSE}/\mathrm{RMSE}_{\mathrm{clim}})$, which is positive when a forecast is more accurate than
climatology.

For probabilistic forecasts, decile and upper-tercile events are week-mean standardized anomalies above the 90th and
66.7th percentiles of the 1979--2018 week means of that grid point within $\pm15$ days of the target week. With the
forecast probability $p_{n,i}$, the fraction of members that exceed the threshold, and the observed outcome
$o_{n,i}\in\{0,1\}$, the Brier score and the Brier skill score are
\begin{equation}
\mathrm{BS}=\frac{1}{N}\sum_{n=1}^{N}\sum_i w_i\big(p_{n,i}-o_{n,i}\big)^2,\qquad
\mathrm{BSS}=1-\frac{\mathrm{BS}}{\mathrm{BS}_{\mathrm{clim}}},
\end{equation}
where $\mathrm{BS}_{\mathrm{clim}}$ is the Brier score of the climatological probability (0.1 for decile and 1/3 for
upper-tercile events). A positive BSS indicates a more skillful forecast than climatology. The BSS is computed globally
and over the NH; the maps of Fig.~\ref{fig:maps} show the BSS of each grid point, with Brier scores smoothed over
$3\times3$ grid cells, whose area-weighted means are therefore not identical to the pooled values of
\EDT{\ref{edtab:prob}}. The ROC area measures how well the forecast probabilities discriminate events from non-events
and is computed on a fixed random subsample of grid points. The spread/RMSE ratio of the 64-member ensemble is
computed on the validation set without rescaling, and the amplitude slope is the latitude-weighted least-squares
regression coefficient of the observed on the forecast anomaly over the globe at weeks 3--4 on the 2022 issue dates.

Significance is assessed by a paired bootstrap over dates with 5{,}000 resamples. For a difference $\Delta$ between two
systems, the two-sided $p$ value is
\begin{equation}
p=2\min\big(\Pr[\Delta^*\le0],\ \Pr[\Delta^*\ge0]\big),
\end{equation}
where $\Delta^*$ is the difference recomputed on a resample of dates, and differences with $p<0.05$ are significant.

\subsection{Confident forecasts}
The confidence of a forecast at a grid point and issue date is the signal-to-noise ratio of its ensemble, the absolute
ensemble-mean standardized anomaly divided by the ensemble standard deviation, computed for each system from its own
members: the 64 members of \model{}, the 50 IFS members and the 51 FuXi-S2S members, none of them calibrated. For each
variable and week, the most confident subset of a system is the set of its highest-ranked grid point--date pairs that
covers a given fraction (100, 50, 20, 10 or 5\%) of the cosine-latitude-weighted area--time of the 91 issue dates; it
is defined from the forecasts alone. Sign accuracy is the area-weighted fraction of pairs in the subset where the
ensemble-mean anomaly has the sign of the observed anomaly. Two systems are compared at the same fraction by the paired
bootstrap over dates, with the subsets held fixed.

\subsection{Case studies}
The five events of Fig.~\ref{fig:cases} and Extended Data Figs.~\ref{edfig:caseprob} and \ref{edfig:casepattern}
illustrate the forecasts: the Western Europe heatwave (T2m; box 36--50$^\circ$\,N, 10$^\circ$\,W--10$^\circ$\,E; 12--21
June), the moisture surge over the Arabian Peninsula and Iran (Q700; 18--33$^\circ$\,N, 42--62$^\circ$\,E; 20 July -- 5
August), the Yangtze heatwave (T2m; 25--35$^\circ$\,N, 100--125$^\circ$\,E; 13 July -- 26 August), the Greenland heat
(T2m; 62--80$^\circ$\,N, 60--20$^\circ$\,W; 30 August -- 12 September) and the Pacific Northwest heat (T2m;
42--60$^\circ$\,N, 130--110$^\circ$\,W; 28 September -- 25 October). The five events were chosen from fifteen named
2022 extremes as illustrations of the forecasts. For each event, we score every 2022 week-3 and week-4 IFS forecast
whose target week overlaps the event dates (10, 14, 30, 10 and 20 forecasts; 84 in total), together with the
forecasts of \model{} and the FuXi-S2S ensemble mean from the same issue dates. The map region is the event
box extended by 15$^\circ$ of latitude and 25$^\circ$ of longitude on each side. Anomalies are in physical units, and
box means of T2m (Fig.~\ref{fig:cases} and the amplitude) are taken over land. The centered pattern correlation $r$ and
the centered RMSE (cRMSE) are area-weighted, over all grid points of the map region, after the regional mean of each
field is removed. The amplitude of an event is the sum of the forecast box means over its forecasts divided by the sum
of the observed box means. The peak panel of Fig.~\ref{fig:cases} is the week-3 forecast with the largest observed
box-mean anomaly, and \ED{\ref{edfig:caseprob}} shows the probability of exceeding the 90th percentile (the decile
event of the Forecast evaluation section) for the same forecasts. The box Brier score is the area-weighted
(cosine-latitude) mean, over all grid points of the event box, land and sea, of the squared difference between the
forecast exceedance probability and the observed exceedance (1 or 0) at the peak week; the climatological reference
forecasts a constant probability of 0.1 at every grid point. \ED{\ref{edfig:global}} shows the peak forecast of the
Western Europe heatwave on the globe; the global ACC of each map is that of the Forecast evaluation section for the
single issue date.

\subsection{Slow-clock diagnostics}
\ED{\ref{edfig:strat}} and Supplementary Table~2 evaluate the slow clock alone (16 members) over the NH extratropics on
every third day of the full 2021--2022 test set ($n{=}230$). Forecast and persistence indices of the stratospheric QBO
(zonal wind at 50 and 100\,hPa) and polar vortex (50-hPa zonal wind and geopotential) and of the tropospheric annular
mode (an Arctic Oscillation-like index of 1000-hPa geopotential), Pacific--North American pattern and North Atlantic
Oscillation (500-hPa geopotential) are correlated with the observed indices, and polar-cap geopotential is evaluated
on 13 pressure levels. The statistical baselines are climatology, damped persistence and a linear inverse model
(LIM)\cite{penland1995}. The ACC of Supplementary Table~2 is computed against a 2004--2018 climatology, and the ranked
probability skill score (RPSS) is quintile-based against a rolling 20-year climatology.

\subsection{Initial-information denial}
Four regions of the initial state are denied in turn: the stratosphere (every variable at 50 and 100\,hPa, globally),
the tropics (every atmospheric variable at every level and at the surface, 20$^\circ$\,S--20$^\circ$\,N), sea surface
temperature (globally) and the NH extratropics (every atmospheric variable below 100\,hPa and at the surface,
20--90$^\circ$\,N). A denied field $x$ becomes $(1-a)x+a\,x_{\mathrm{clim}}$, with $a=1$ inside the region and a
$\cos^2$ ramp from 1 to 0 over 5$^\circ$ of latitude outside the edges of the tropical and extratropical regions. The
climatology $x_{\mathrm{clim}}$ is the zero standardized anomaly for GridClock, the slow clock and the trailing means,
and the 1990--2017 monthly climatology of the 00 and 12\,UTC states, interpolated linearly between mid-months, for
\ltname{}, whose persisted sea surface temperature anomaly is set to zero. Every piece of initial information a
component reads is denied: the two initial days of GridClock; the weekly latent of the week ending on the initial
date, the daily-latent predictors, the 30-day mean sea surface temperature predictors and the sea surface temperature
tokens of the slow clock; the windows of the trailing means; and the 00 and 12\,UTC initial states of \ltname{}. All
components are rerun with their full ensembles and fused with the fixed weights, candidate scales and gain of the main
forecast. A control run through the same code without denial, sharing the random streams of the denied runs, is the
reference. The loss of skill is the control ACC minus the denied ACC, relative to the control ACC, and is tested by
the paired bootstrap over dates. To attribute a loss to a component, the denial is also applied to one component at a
time, with the candidates of the other components taken from the control run.
\subsection{Model setting and computation}
All models are implemented in PyTorch and trained on NVIDIA A40 GPUs. GridClock trains in 35\,h on two A40 GPUs plus
13\,h on one, and a 64-member, 42-day GridClock forecast takes 1\,min. \ltname{} trains on two A40 GPUs (data
parallel) for stages 1--2 and on one A40 per stage-3 run (19.9\,h, 6.6\,h and $3\times4.1$\,h). The GeoVAE trains in
4.5\,h and MaskGen in 16\,min on one A40, and the fusion is fitted in seconds on a CPU. The optimizers, learning
rates, schedules and batch sizes of every component are listed in Supplementary Table~1.

\section{Data availability}
ERA5 is available from the Copernicus Climate Data Store (\url{https://cds.climate.copernicus.eu}) and the ECMWF
extended-range ensemble from the WeatherBench2 public archive (\url{https://weatherbench2.readthedocs.io}). The
FuXi-S2S weights are available from their authors' release (\url{https://doi.org/10.5281/zenodo.15718402}).

\section{Code availability}
Model, training, evaluation and figure scripts are available from the corresponding author on reasonable request.

\section{Acknowledgements}
This work used the ERA5 reanalysis of the Copernicus Climate Change Service (C3S) at ECMWF and the ECMWF
extended-range ensemble distributed through the WeatherBench2 public archive. We thank the FuXi-S2S authors for
releasing their model weights.

\section{Author contributions}
M.C. conceived the study, developed the model and analysis pipeline, performed all experiments and analyses, and wrote
the manuscript.

\section{Competing interests}
The author declares no competing interests.

\section{Additional information}
Correspondence and requests for materials should be addressed to M.C.

\clearpage
\section*{Extended Data}
\setcounter{figure}{0}
\renewcommand{\figurename}{Extended Data Fig.}

\begin{figure}[!htbp]
\centering
\centerline{\includegraphics[width=\textwidth]{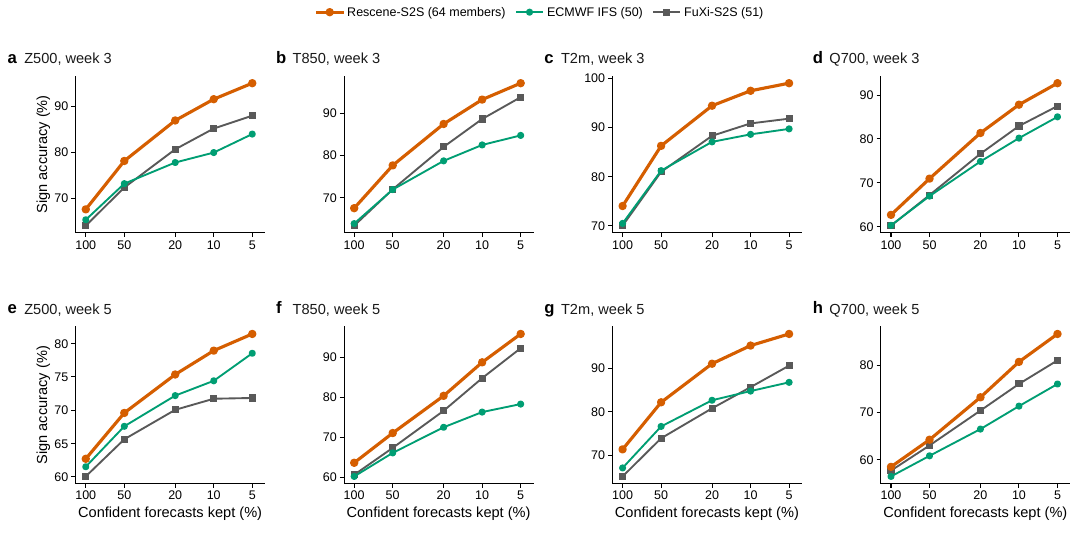}}
\caption{\textbf{Confident forecasts of \model{} are right more often.} Sign accuracy of the ensemble-mean week-mean
anomaly (the percentage of grid points and issue dates at which its sign matches that of the observed anomaly), global,
on the 91 IFS issue dates of 2022, as each system keeps only its most confident forecasts, ranked by its own
signal-to-noise ratio (ensemble-mean anomaly over ensemble spread; Methods): 100\% keeps every forecast and 5\% the
most confident twentieth of the area--time. \model{} (64 members), the ECMWF IFS ensemble (50 members) and the
FuXi-S2S ensemble (51 members), none calibrated. \textbf{a}--\textbf{d}, Week 3; \textbf{e}--\textbf{h}, week 5;
Z500, T850, T2m and Q700. The accuracy of every system rises as the subset narrows, and that of \model{} is the highest
at every fraction.}
\label{edfig:windows}
\end{figure}

\begin{figure}[!htbp]
\centering
\centerline{\includegraphics[width=\textwidth]{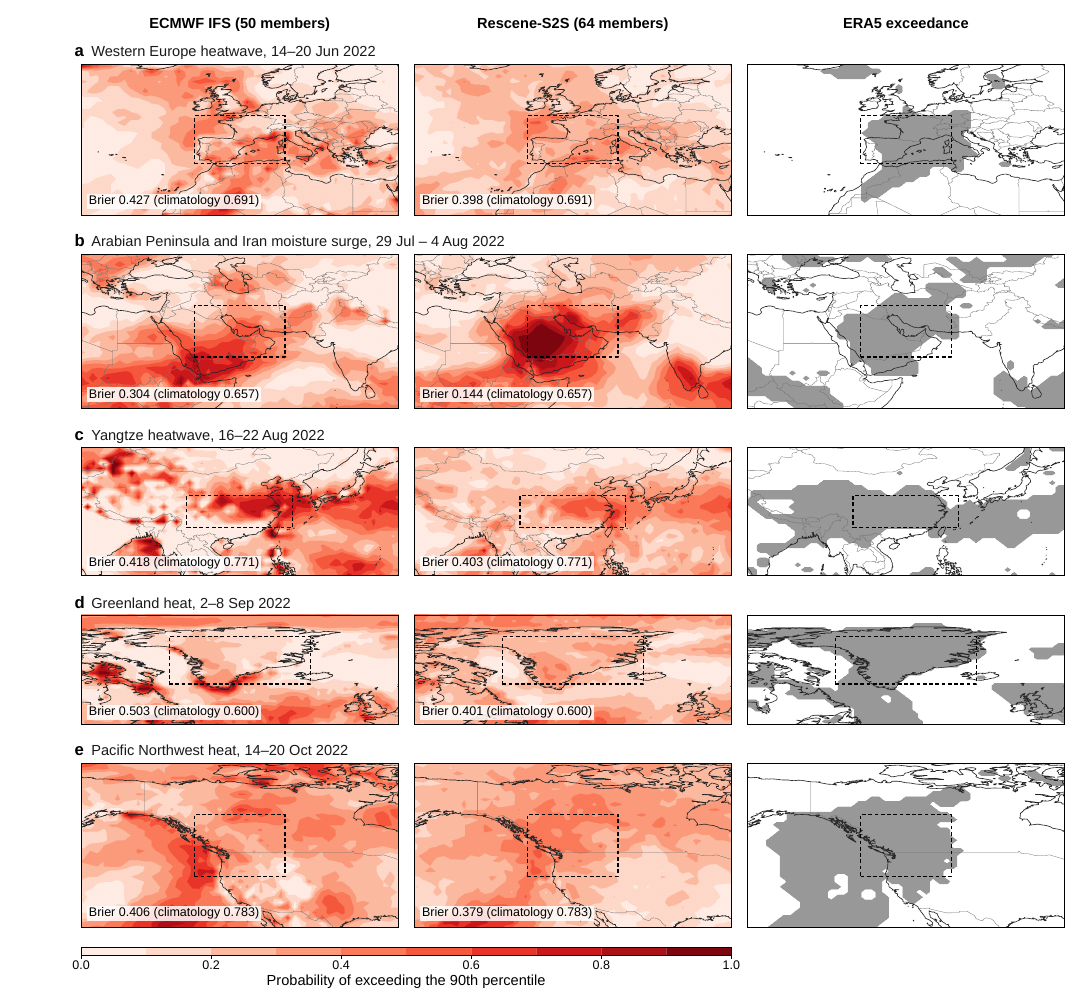}}
\caption{\textbf{Probability of exceeding the 90th percentile at week 3 for the five 2022 extremes of
Fig.~\ref{fig:cases}}, at the same peak weeks and from the same issue dates. Columns: ECMWF IFS (50 members), \model{}
(64 members) and the observed exceedance in ERA5 (gray). \textbf{a}--\textbf{e}, Events as in Fig.~\ref{fig:cases}.
The dashed box is the event box. Each forecast panel gives the area-weighted Brier score over all grid points of the
event box and, in parentheses, that of climatology, the constant probability of 0.1.}
\label{edfig:caseprob}
\end{figure}

\begin{figure}[!htbp]
\centering
\centerline{\includegraphics[width=0.66\textwidth]{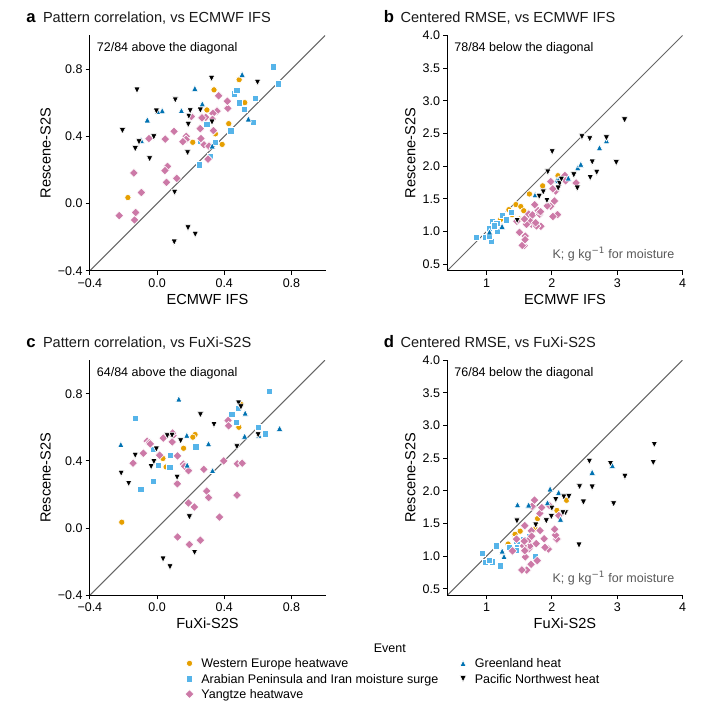}}
\caption{\textbf{Pattern skill of the 84 event forecasts.} Every 2022 week-3 and week-4 IFS forecast whose target
week overlaps one of the five events of Fig.~\ref{fig:cases}; one dot per forecast, colored by event. \textbf{a},
Centered pattern correlation over the map region of \model{} against that of the IFS ensemble mean. \textbf{b},
Centered RMSE (K or g\,kg$^{-1}$) of \model{} against that of the IFS ensemble mean. \textbf{c},\textbf{d}, As
\textbf{a},\textbf{b} against the FuXi-S2S ensemble mean (51 members). \model{} has the higher pattern correlation in
72 and the lower centered RMSE in 78 of the 84 forecasts against the IFS ensemble mean, and in 64 and 76 against the
FuXi-S2S ensemble mean.}
\label{edfig:casepattern}
\end{figure}

\begin{figure}[!htbp]
\centering
\centerline{\includegraphics[width=\textwidth]{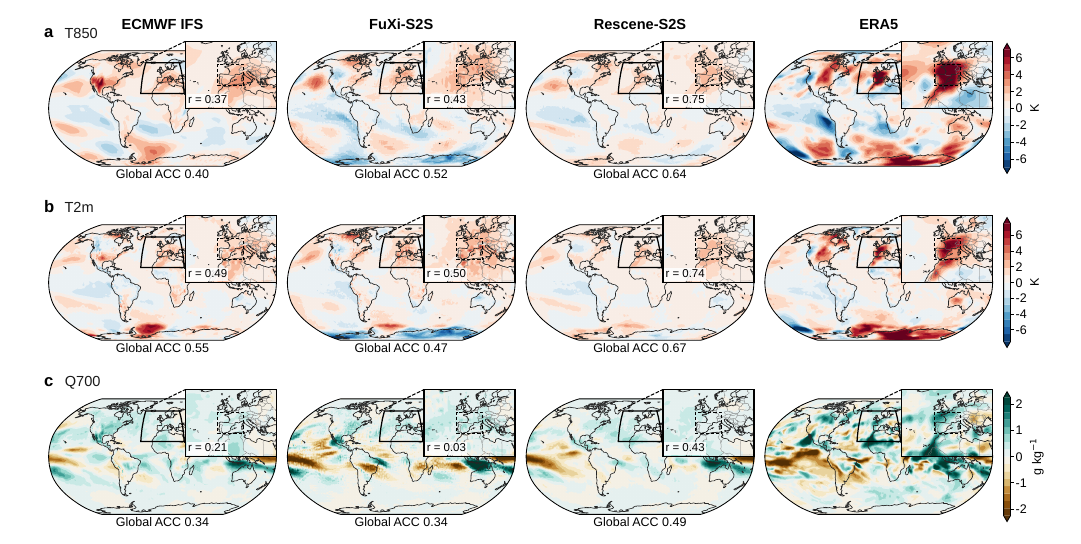}}
\caption{\textbf{Global view of the week-3 forecast of the Western Europe heatwave.} Forecast issued on 30 May 2022
for 14--20 June, as in Fig.~\ref{fig:cases}a. Columns: ECMWF IFS ensemble mean, FuXi-S2S ensemble mean (51 members),
\model{} and ERA5, as week-mean anomalies in physical units. \textbf{a}, T850. \textbf{b}, T2m. \textbf{c}, Q700.
The solid frame on each map is the map region of Fig.~\ref{fig:cases}a, enlarged in the inset, and the dashed box is
the event box. Each forecast panel gives its global ACC below the map and, in the inset, its centered pattern
correlation $r$ over the map region. Color scales are common to the four maps of each row.}
\label{edfig:global}
\end{figure}

\begin{figure}[!htbp]
\centering
\centerline{\includegraphics[width=\textwidth]{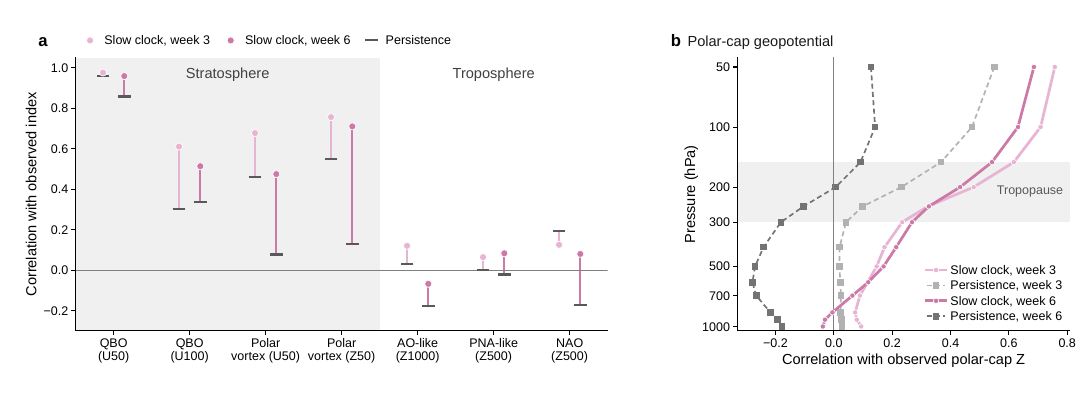}}
\caption{\textbf{Where the slow clock's long-lead skill comes from} (full 2021--2022 test set, $n{=}230$).
\textbf{a}, Correlation with the observed index of the slow-clock forecast at weeks 3 and 6 (dots) and of persistence
(horizontal bars) for stratospheric indices (gray background: the QBO at 50 and 100\,hPa zonal wind, U50 and U100, and the
polar vortex at U50 and 50-hPa geopotential, Z50) and tropospheric indices (an Arctic Oscillation-like index of
1000-hPa geopotential, Z1000, and Pacific--North American-like and North Atlantic Oscillation indices of Z500): the
slow clock keeps the stratospheric signal to week 6, whereas tropospheric indices are near zero. \textbf{b},
Correlation of polar-cap geopotential with observations by pressure level at weeks 3 and 6, for the slow clock and
persistence: skill drops sharply across the tropopause (gray band).}
\label{edfig:strat}
\end{figure}

\begin{figure}[!htbp]
\centering
\centerline{\includegraphics[width=\textwidth]{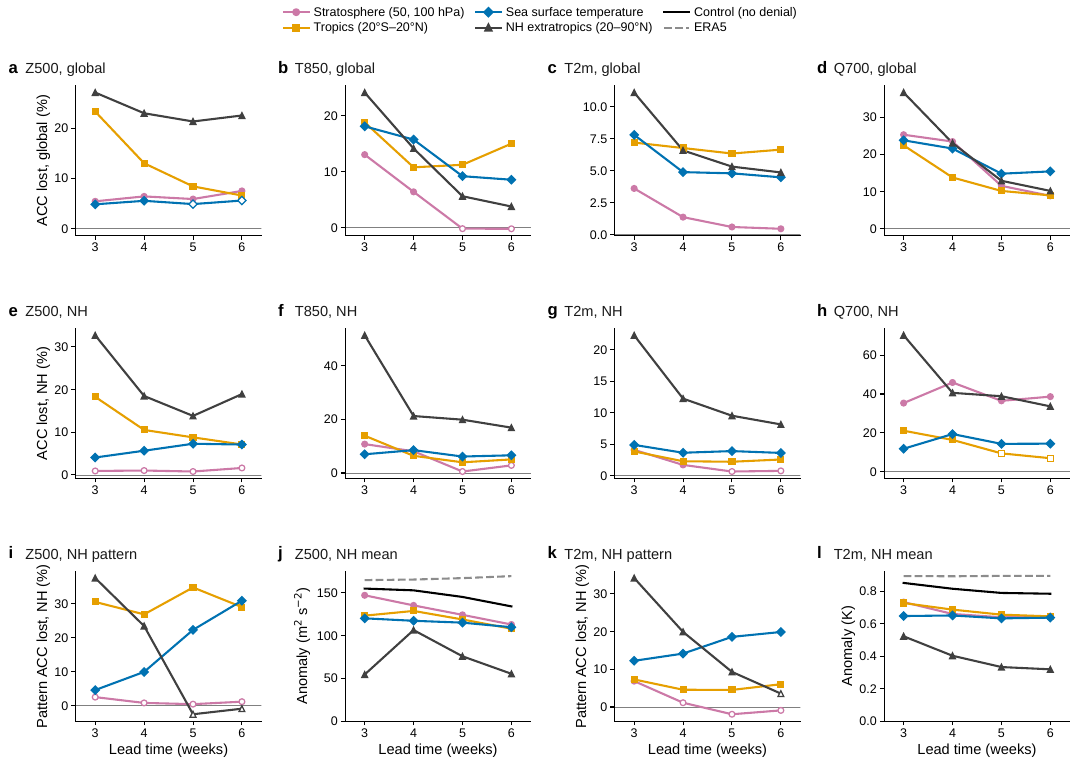}}
\caption{\textbf{Initial information behind the skill of \model{}.} Loss of skill when one region of the initial state
is replaced by climatology in every component and \model{} is rerun with the fusion fixed, relative to a control run
through the same code, on the 91 IFS issue dates of 2022 (Methods): the stratosphere (50 and 100\,hPa, globally), the
tropics (20$^\circ$\,S--20$^\circ$\,N), sea surface temperature (globally) and the NH extratropics (20--90$^\circ$\,N,
below 100\,hPa). \textbf{a}--\textbf{d}, Global ACC lost (\%) for Z500, T850, T2m and Q700. \textbf{e}--\textbf{h}, NH
(20--80$^\circ$\,N) ACC lost. \textbf{i},\textbf{k}, NH pattern-only ACC (NH-mean anomaly removed from forecast and
observation) lost for Z500 and T2m. \textbf{j},\textbf{l}, Date-mean NH-mean anomaly of Z500 (m$^2$\,s$^{-2}$) and T2m (K) for the
control, each denial and ERA5. Filled markers: loss significant (paired bootstrap over dates, $p<0.05$). At weeks 5 and
6, the Z500 pattern is lost without the tropical state or sea surface temperature, and the NH extratropical state sets
the hemispheric mean.}
\label{edfig:denial}
\end{figure}

\clearpage
\setcounter{table}{0}
\renewcommand{\tablename}{Extended Data Table}

\begin{table}[!htbp]
\centering
\scriptsize
\caption{\textbf{Fast-clock variants.} Northern-Hemisphere (20--80$^\circ$\,N) ACC of week means on 244 validation
initializations (2019--2020); $^\dagger$122 initializations of 2020. Dashes: not evaluated.}
\label{edtab:variants}
\begin{adjustbox}{max width=\textwidth}
\begin{tabular}{lccccc}
\toprule
Fast-clock variant (validation, NH ACC) & params & Z500 wk1 & Z500 wk2 & Z500 wk3 & Q700 wk2 \\
\midrule
Weekly-jump generator, own frames & 2.29M & 0.641 & 0.377 & 0.343 & 0.092 \\
Latent, deterministic MSE & 6.8M & 0.798 & 0.472 & 0.353 & 0.246 \\
\quad loss on leading 256 latent EOFs & 6.8M & 0.781 & 0.417 & -- & 0.163 \\
\quad fine-tuned on decoded week means & 6.8M & 0.803 & 0.448 & -- & 0.249 \\
\quad delay embedding, 6 past days & 7.6M & 0.766 & 0.459 & 0.379 & -- \\
\quad joint 1/2/4-day steps & 6.8M & 0.743 & 0.443 & 0.381 & -- \\
\quad larger + input noise 0.5 & 15.5M & 0.810 & 0.491 & 0.354 & 0.265 \\
Latent, stochastic fair CRPS, 16 members & 15.5M & 0.819 & 0.480 & 0.362 & 0.290 \\
Latent, stochastic fair CRPS, 64 members & 15.5M & 0.823 & 0.501 & 0.379 & 0.310 \\
GridClock, 12 blocks, linear head, 64 members & 51.5M & 0.939 & 0.652 & 0.475 & 0.455 \\
GridClock, 12 blocks, conv. head, 64 members & 51.5M & 0.941 & 0.650 & 0.466 & 0.449 \\
GridClock, 24 blocks, conv. head, 64 members & 99.3M & 0.939 & 0.644 & 0.465 & 0.455 \\
\ltname{} at width 384, 12\,h, 18 members$^\dagger$ & 20.8M & 0.967 & 0.728 & 0.495 & 0.576 \\
\textbf{\ltname, 12\,h, 18 members}$^\dagger$ & 68.9M & \textbf{0.969} & \textbf{0.749} & \textbf{0.511} & \textbf{0.600} \\
\bottomrule
\end{tabular}
\end{adjustbox}
\end{table}

\begin{table}[!htbp]
\centering
\scriptsize
\caption{\textbf{The forecasts of Table~\ref{tab:main} over the Northern Hemisphere.} NH (20--80$^\circ$\,N) ACC and
pattern-only ACC after removing the NH-mean anomaly of each field, with paired-bootstrap $p$ values. Ours: \model{}.
\model{} leads T850 and T2m on NH ACC at every week and Q700 at week 3, and leads T2m on pattern-only ACC at every week,
T850 at weeks 3--5 and Q700 at week 3 ($p<0.05$); NH Z500 is tied at weeks 3--5.}
\label{edtab:nh}
\begin{adjustbox}{max width=\textwidth}
\begin{tabular}{llcccccc}
\toprule
 & & \multicolumn{3}{c}{NH (20--80$^\circ$\,N) ACC} & \multicolumn{3}{c}{NH pattern-only ACC (NH mean removed)} \\
Variable & Wk & Ours & IFS & $p$ & Ours & IFS & $p$ \\
\midrule
Z500 (m$^2$\,s$^{-2}$) & 3 & 0.462 & 0.476 & $p{=}0.188$ & 0.334 & 0.340 & $p{=}0.688$ \\
 & 4 & 0.385 & 0.388 & $p{=}0.732$ & 0.209 & 0.192 & $p{=}0.269$ \\
 & 5 & 0.341 & 0.362 & $p{=}0.052$ & 0.129 & 0.149 & $p{=}0.230$ \\
 & 6 & 0.322 & 0.350 & $p{=}0.007$ & 0.094 & 0.136 & $p{=}0.023$ \\
\midrule
T850 (K) & 3 & 0.453 & 0.342 & $p{<}0.001$ & 0.339 & 0.247 & $p{<}0.001$ \\
 & 4 & 0.368 & 0.234 & $p{<}0.001$ & 0.186 & 0.117 & $p{<}0.001$ \\
 & 5 & 0.325 & 0.202 & $p{<}0.001$ & 0.109 & 0.079 & $p{=}0.032$ \\
 & 6 & 0.296 & 0.186 & $p{<}0.001$ & 0.050 & 0.063 & $p{=}0.382$ \\
\midrule
T2m (K) & 3 & 0.628 & 0.511 & $p{<}0.001$ & 0.453 & 0.381 & $p{<}0.001$ \\
 & 4 & 0.577 & 0.430 & $p{<}0.001$ & 0.355 & 0.269 & $p{<}0.001$ \\
 & 5 & 0.549 & 0.393 & $p{<}0.001$ & 0.299 & 0.220 & $p{<}0.001$ \\
 & 6 & 0.529 & 0.370 & $p{<}0.001$ & 0.258 & 0.192 & $p{<}0.001$ \\
\midrule
Q700 (g\,kg$^{-1}$) & 3 & 0.331 & 0.304 & $p{=}0.001$ & 0.297 & 0.266 & $p{<}0.001$ \\
 & 4 & 0.215 & 0.207 & $p{=}0.382$ & 0.166 & 0.156 & $p{=}0.218$ \\
 & 5 & 0.157 & 0.166 & $p{=}0.367$ & 0.094 & 0.108 & $p{=}0.193$ \\
 & 6 & 0.139 & 0.168 & $p{=}0.009$ & 0.065 & 0.109 & $p{<}0.001$ \\
\bottomrule
\end{tabular}
\end{adjustbox}
\end{table}

\begin{table}[!htbp]
\centering
\scriptsize
\setlength{\tabcolsep}{2.6pt}
\caption{\textbf{Probabilistic verification against the FuXi-S2S 51-member and IFS 50-member ensembles, 2022.}
Events per grid point from 1979--2018 week means ($\pm15$ days). spread/RMSE: \model{} on validation (no rescaling).
Ours: \model{}; FuXi: FuXi-S2S. Bold applies to the global decile BSS (higher than both and significant, paired
bootstrap over dates; $p<0.001$ against the IFS, $p<0.05$ against FuXi-S2S) and to the highest of the three ROC
areas. ROC areas are computed on the same fixed random subsample of grid points for all three systems. \model{} has the
highest BSS in every NH and upper-tercile cell.}
\label{edtab:prob}
\begin{adjustbox}{max width=\textwidth}
\begin{tabular}{llc|ccc|ccc|ccc|ccc|ccc}
\toprule
 & & & \multicolumn{9}{c|}{Decile events ($>$90th percentile)} & \multicolumn{6}{c}{Upper-tercile events} \\
 & & spread/ & \multicolumn{3}{c|}{BSS global} & \multicolumn{3}{c|}{BSS NH} & \multicolumn{3}{c|}{ROC area} & \multicolumn{3}{c|}{BSS global} & \multicolumn{3}{c}{ROC area} \\
Var. & Wk & RMSE & Ours & FuXi & IFS & Ours & FuXi & IFS & Ours & FuXi & IFS & Ours & FuXi & IFS & Ours & FuXi & IFS \\
\midrule
Z500 & 3 & 0.97 & \textbf{+0.102} & +0.015 & $-$0.378 & +0.098 & +0.014 & $-$0.007 & \textbf{0.695} & 0.627 & 0.658 & +0.172 & +0.050 & $-$0.005 & \textbf{0.682} & 0.652 & 0.643 \\
 & 4 & 0.97 & \textbf{+0.053} & +0.012 & $-$0.413 & +0.053 & +0.011 & $-$0.072 & \textbf{0.627} & 0.594 & 0.599 & +0.112 & +0.046 & $-$0.056 & \textbf{0.631} & 0.619 & 0.594 \\
 & 5 & 0.97 & +0.021 & +0.012 & $-$0.452 & +0.026 & +0.014 & $-$0.092 & 0.581 & \textbf{0.582} & 0.581 & +0.060 & +0.025 & $-$0.085 & \textbf{0.589} & 0.585 & 0.577 \\
 & 6 & 0.97 & \textbf{+0.022} & +0.007 & $-$0.475 & +0.021 & +0.010 & $-$0.087 & 0.573 & \textbf{0.577} & 0.576 & +0.049 & +0.013 & $-$0.099 & 0.577 & \textbf{0.590} & 0.573 \\
\midrule
T850 & 3 & 1.01 & \textbf{+0.078} & $-$0.042 & $-$0.084 & +0.081 & $-$0.020 & $-$0.004 & \textbf{0.671} & 0.616 & 0.631 & +0.146 & +0.005 & +0.039 & \textbf{0.673} & 0.637 & 0.632 \\
 & 4 & 1.01 & \textbf{+0.046} & $-$0.034 & $-$0.108 & +0.041 & $-$0.023 & $-$0.045 & \textbf{0.608} & 0.595 & 0.577 & +0.098 & +0.010 & $-$0.002 & \textbf{0.618} & 0.605 & 0.588 \\
 & 5 & 1.02 & \textbf{+0.033} & $-$0.021 & $-$0.122 & +0.021 & $-$0.026 & $-$0.057 & 0.580 & \textbf{0.583} & 0.559 & +0.082 & +0.014 & $-$0.016 & \textbf{0.597} & 0.595 & 0.576 \\
 & 6 & 1.02 & \textbf{+0.025} & $-$0.018 & $-$0.126 & +0.015 & $-$0.029 & $-$0.057 & 0.565 & \textbf{0.570} & 0.550 & +0.070 & +0.007 & $-$0.026 & 0.580 & \textbf{0.589} & 0.569 \\
\midrule
T2m & 3 & 1.07 & \textbf{+0.198} & +0.048 & +0.143 & +0.189 & +0.080 & +0.143 & \textbf{0.739} & 0.685 & 0.711 & +0.277 & +0.132 & +0.208 & \textbf{0.726} & 0.697 & 0.709 \\
 & 4 & 1.07 & \textbf{+0.159} & +0.045 & +0.091 & +0.138 & +0.054 & +0.077 & \textbf{0.700} & 0.666 & 0.674 & +0.235 & +0.113 & +0.157 & \textbf{0.691} & 0.670 & 0.672 \\
 & 5 & 1.08 & \textbf{+0.138} & +0.033 & +0.063 & +0.113 & +0.033 & +0.050 & \textbf{0.677} & 0.639 & 0.650 & +0.213 & +0.073 & +0.131 & \textbf{0.671} & 0.646 & 0.654 \\
 & 6 & 1.07 & \textbf{+0.126} & +0.024 & +0.046 & +0.100 & +0.025 & +0.038 & \textbf{0.662} & 0.621 & 0.640 & +0.198 & +0.039 & +0.114 & \textbf{0.656} & 0.630 & 0.643 \\
\midrule
Q700 & 3 & 1.04 & \textbf{+0.070} & $-$0.064 & +0.010 & +0.044 & $-$0.057 & +0.012 & \textbf{0.637} & 0.592 & 0.623 & +0.104 & $-$0.035 & +0.047 & \textbf{0.631} & 0.603 & 0.609 \\
 & 4 & 1.04 & \textbf{+0.029} & $-$0.064 & $-$0.023 & +0.014 & $-$0.056 & $-$0.023 & \textbf{0.579} & 0.571 & 0.573 & +0.061 & $-$0.030 & +0.008 & \textbf{0.583} & 0.574 & 0.568 \\
 & 5 & 1.04 & \textbf{+0.023} & $-$0.111 & $-$0.031 & +0.004 & $-$0.065 & $-$0.035 & 0.560 & \textbf{0.566} & 0.557 & +0.049 & $-$0.050 & $-$0.004 & \textbf{0.566} & 0.564 & 0.556 \\
 & 6 & 1.03 & \textbf{+0.018} & $-$0.077 & $-$0.033 & +0.001 & $-$0.058 & $-$0.032 & 0.545 & \textbf{0.558} & 0.552 & +0.043 & $-$0.040 & $-$0.010 & 0.553 & \textbf{0.557} & 0.551 \\
\bottomrule
\end{tabular}
\end{adjustbox}
\end{table}

\begin{table}[!htbp]
\centering
\scriptsize
\caption{\textbf{Grid-point temporal correlation.} Area-mean TCC on the 91 IFS issue dates of 2022 for the fusion
without \ltname{} (slow clock + GridClock), the full \model{} and the IFS ensemble mean. Bold: higher of \model{} and
IFS.}
\label{edtab:tcc}
\begin{adjustbox}{max width=\textwidth}
\begin{tabular}{llccc}
\toprule
Var. & Wk & Slow + GridClock & \model & IFS \\
\midrule
Z500 & 3 & 0.342 & \textbf{0.388} & 0.372 \\
 & 4 & 0.231 & \textbf{0.253} & 0.242 \\
 & 5 & 0.120 & 0.129 & \textbf{0.173} \\
 & 6 & 0.059 & 0.062 & \textbf{0.160} \\
\midrule
T850 & 3 & 0.274 & \textbf{0.351} & 0.323 \\
 & 4 & 0.172 & \textbf{0.205} & 0.195 \\
 & 5 & 0.116 & 0.126 & \textbf{0.149} \\
 & 6 & 0.060 & 0.061 & \textbf{0.124} \\
\midrule
T2m & 3 & 0.295 & 0.357 & \textbf{0.391} \\
 & 4 & 0.197 & 0.219 & \textbf{0.279} \\
 & 5 & 0.136 & 0.148 & \textbf{0.226} \\
 & 6 & 0.088 & 0.097 & \textbf{0.191} \\
\midrule
Q700 & 3 & 0.204 & \textbf{0.288} & 0.279 \\
 & 4 & 0.119 & 0.156 & \textbf{0.181} \\
 & 5 & 0.082 & 0.089 & \textbf{0.149} \\
 & 6 & 0.040 & 0.049 & \textbf{0.136} \\
\midrule
U850 & 3 & 0.230 & \textbf{0.313} & 0.289 \\
 & 4 & 0.120 & 0.163 & \textbf{0.169} \\
 & 5 & 0.059 & 0.074 & \textbf{0.118} \\
 & 6 & 0.019 & 0.026 & \textbf{0.105} \\
\midrule
U200 & 3 & 0.333 & \textbf{0.409} & 0.383 \\
 & 4 & 0.202 & \textbf{0.242} & 0.227 \\
 & 5 & 0.110 & 0.121 & \textbf{0.153} \\
 & 6 & 0.062 & 0.062 & \textbf{0.129} \\
\bottomrule
\end{tabular}
\end{adjustbox}
\end{table}

\begin{table}[!htbp]
\centering
\scriptsize
\setlength{\tabcolsep}{5pt}
\caption{\textbf{Ablation of the clocks, week 3.} Each cell: test (2022) global ACC / test RMSE (m$^2$\,s$^{-2}$, K, K,
g\,kg$^{-1}$); every fusion is fitted on the 2020 validation initializations.}
\label{edtab:ablation}
\begin{adjustbox}{max width=\textwidth}
\begin{tabular}{lcccc}
\toprule
Setting & Z500 & T850 & T2m & Q700 \\
\midrule
Slow clock alone & 0.322 / 549 & 0.476 / 2.126 & 0.628 / 1.706 & 0.323 / 0.889 \\
Slow clock + GridClock & 0.470 / 531 & 0.539 / 2.072 & 0.668 / 1.658 & 0.409 / 0.856 \\
Slow clock + \ltname & 0.428 / 530 & 0.558 / 2.030 & 0.668 / 1.639 & 0.466 / 0.828 \\
\textbf{Slow clock + GridClock + \ltname{} (\model)} & \textbf{0.496 / 524} & \textbf{0.573 / 2.024} & \textbf{0.687 / 1.622} & \textbf{0.475 / 0.824} \\
IFS ensemble mean & 0.382 / 535 & 0.417 / 2.126 & 0.548 / 1.778 & 0.391 / 0.876 \\
\bottomrule
\end{tabular}
\end{adjustbox}
\end{table}

\clearpage
\section*{Supplementary Information}
\setcounter{table}{0}
\renewcommand{\tablename}{Supplementary Table}

Supplementary Table~1 lists the model and training configuration of every component of \model{}, and
Supplementary Table~2 compares the slow clock alone with statistical baselines.

\begin{table}[!htbp]
\centering
\scriptsize
\setlength{\tabcolsep}{3.2pt}
\caption{\textbf{Model and training configuration of \model.} Top: GeoVAE, slow clock, GridClock and multi-clock
fusion. Bottom: the second fast clock, \ltname{}.}
\label{sitab:config}
\begin{adjustbox}{max width=\textwidth}
\begin{tabular}{L{2.0cm}L{3.3cm}L{3.3cm}L{4.4cm}L{2.4cm}}
\toprule
 & GeoVAE (frozen) & Slow clock: MaskGen & Fast clock: GridClock & Multi-clock fusion \\
\midrule
Parameters & 53.1M & 2.29M & 99.3M & 16--18 weights per variable/week \\
Architecture & conv. encoder/decoder, geocyclic padding\cite{karina}; latent $512\times8\times15$ & width 192, depth 4, 4 heads, 3D RoPE, adaLN-single, Gaussian head & width 576, depth 24 (grown from 12), 8 heads, $4\times4$ patches (1{,}800 tokens), SwiGLU, RMSNorm + QK-norm, 3D RoPE, adaLN, convolutional output head (64 ch) & linear blend + least-squares gain \\
Input & daily / weekly fields, 69 atmospheric channels & week-0 latent frame with 8 SST token channels, 150 latent EOFs, 40 SST EOFs, day of year & $\vb{X}_t$, $\vb{X}_t-\vb{X}_{t-1}$, 8-ch noise field, day of year, 16-d noise vector & 10 slow + up to 8 fast candidates \\
Training data & 14{,}610 days, 1979--2018 & 7{,}290 weekly cases, 1979--2018 & every day of 1979--2018 & 122 validation inits, 2020 \\
Objective & MSE + KL ($\beta{=}5{\times}10^{-5}$) & closed-form Gaussian CRPS on masked tokens (atmosphere 0.9, SST 0.1), cosine mask schedule & fair CRPS, 2 members, unrolled 1$\rightarrow$8-day rollouts & mean global ACC (coordinate ascent) \\
Optimizer & AdamW, lr $2{\times}10^{-4}$, wd $10^{-5}$ & AdamW, lr $3{\times}10^{-4}$, wd 0.05, $\beta{=}(0.9,0.95)$ & AdamW, lr $3/2/1.5/0.5{\times}10^{-4}$ (4 stages), wd 0.05, $\beta{=}(0.9,0.95)$ & grid $\{-0.6,\dots,2.0\}$, step 0.1 \\
Schedule & 80 epochs, 10 warm-up, cosine & early stopping (patience 25), condition dropout 0.1 & 16 + 8 + 6 + 2 epochs, warm-up, cosine & 6 sweeps \\
Batch & 32 & 32 & 4 inits/GPU $\times$ 2 GPUs $\times$ 2 members & -- \\
Other & grad. clip 1.0 & grad. clip 1.0 & grad. clip 1.0, bfloat16, activation checkpointing & -- \\
Inference & -- & 64 members, 8-step random-order unmasking, temperature 1.8 & 64 members $\times$ 42 days & -- \\
Hardware / time & 1 A40, 4.5\,h & 1 A40, 16\,min & 2 A40, 35\,h + 1 A40, 13\,h; 1\,min per 64-member forecast & seconds (CPU) \\
\bottomrule
\end{tabular}
\end{adjustbox}

\vspace{10pt}
\setlength{\tabcolsep}{4pt}
\begin{adjustbox}{max width=\textwidth}
\begin{tabular}{L{2.6cm}L{13.2cm}}
\toprule
\multicolumn{2}{l}{\textbf{Second fast clock: \ltname}} \\
\midrule
Parameters & 68.9M \\
Architecture & two-stage StepsNet\cite{sonny}: geocyclic-padded convolutional stems, $2\times2$ patches ($61\times120$ tokens); Step~1 on dynamics tokens (width 384, 6 blocks), Step~2 on dynamics + thermodynamics tokens (width 768, 6 blocks); adaLN, global attention with 2D RoPE, SwiGLU, dropout 0.1; convolutional head predicting the normalized 12\,h tendency \\
Input & 82 prognostic channels at $t-12$\,h and $t$, sea surface temperature, land--sea mask, orography, top-of-atmosphere insolation at $t$, $t+6$\,h, $t+12$\,h \\
Training data & 00/12\,UTC states of 1979--2018; rollout fine-tuning on 2007--2018 \\
Objective & stage 1: latitude-weighted RMSE; stage 2: fair CRPS over 2 Monte Carlo dropout members; stage 3: fair CRPS on unrolled 2--6-step (1--3-day) rollouts, 10\,m wind loss weight 1.0 \\
Optimizer & Muon\cite{muon} + AdamW; lr $5{\times}10^{-4}$ / $2{\times}10^{-4}$ / $10^{-4}$ and $3{\times}10^{-5}$ (stages 1/2/3), wd 0.1, EMA 0.999 \\
Schedule / batch & 30 + 5 + 1 epochs, warm-up, cosine; batch 16 / 8 / 2 \\
Inference & 3 fine-tuned checkpoints $\times$ 6 dropout members = 18 members, 56 steps (28 days), persisted sea surface temperature anomaly \\
Hardware / time & 2 A40 (data parallel) for stages 1--2, 1 A40 per stage-3 run; 19.9\,h + 6.6\,h + 3 $\times$ 4.1\,h \\
\bottomrule
\end{tabular}
\end{adjustbox}
\end{table}

\begin{table}[!htbp]
\centering
\scriptsize
\caption{\textbf{Slow clock versus statistical baselines} (slow clock alone, 16 members), NH extratropics, full
2021--2022 test set every third day ($n{=}230$). ACC is computed against a 2004--2018 climatology; RPSS is quintile-based
against a rolling 20-year climatology. Ours: slow clock; Pers.:
persistence.}
\label{sitab:slow}
\begin{adjustbox}{max width=\textwidth}
\begin{tabular}{llcccccc}
\toprule
Variable & Week & RMSE Ours & RMSE Clim. & ACC Ours & ACC LIM & ACC Pers. & RPSS Ours (LIM / Pers.) \\
\midrule
T2m (K)    & 3 & 1.776 & 1.869 & 0.478 & 0.346 & 0.329 & +0.055 \; ($-0.035$ / $-0.054$) \\
T2m (K)    & 4 & 1.771 & 1.865 & 0.458 & 0.326 & 0.308 & +0.041 \; ($-0.045$ / $-0.064$) \\
T2m (K)    & 5 & 1.768 & 1.865 & 0.448 & 0.321 & 0.292 & +0.034 \; ($-0.050$ / $-0.072$) \\
T2m (K)    & 6 & 1.765 & 1.863 & 0.442 & 0.324 & 0.271 & +0.029 \; ($-0.047$ / $-0.083$) \\
Z500 (m$^2$\,s$^{-2}$) & 3 & 565 & 585 & 0.423 & 0.372 & 0.295 & +0.025 \; ($-0.019$ / $-0.063$) \\
Z500 (m$^2$\,s$^{-2}$) & 4 & 569 & 586 & 0.412 & 0.347 & 0.291 & +0.018 \; ($-0.033$ / $-0.065$) \\
Z500 (m$^2$\,s$^{-2}$) & 5 & 571 & 587 & 0.405 & 0.335 & 0.297 & +0.013 \; ($-0.040$ / $-0.063$) \\
Z500 (m$^2$\,s$^{-2}$) & 6 & 568 & 586 & 0.407 & 0.340 & 0.295 & +0.014 \; ($-0.037$ / $-0.065$) \\
\bottomrule
\end{tabular}
\end{adjustbox}
\end{table}

\end{document}